**PAPER**

# $G^2AN$: Wasserstein generative adversarial networks with multi-conditional classification for gait signals in extreme data scarcity

**Thomas Gosney**[1] **and Marios Impraimakis**[2,*]

[1] Department of Electronic and Electrical Engineering, University of Bath BA2 7AY Bath, United Kingdom
[2] Department of Mechanical Engineering, University of Bath, BA2 7AY Bath, United Kingdom
[*] Author to whom any correspondence should be addressed.

**E-mail: mi595@bath.ac.uk**

## Abstract

The artificial intelligence introduction to signal processing is constrained by the scarcity of labelled data, particularly for gait analysis which has a great impact in bio-measurement and progressive neurological conditions such as Parkinson’s disease. Synthetic data augmentation, in which artificial training samples are generated to expand the effective dataset, offers a route around this constraint. This study develops a novel gait multi-conditional Wasserstein generative adversarial network ($G^2AN$) with gradient penalty to generate synthetic vertical ground reaction force gait signals conditioned on Hoehn & Yahr severity stage and evaluate them as augmentation for downstream Parkinson’s disease classification. Synthetic-data augmentation raised binary Parkinson’s disease detection accuracy from 65% to 85% and four-class severity staging accuracy from 32% to 76%, with the largest gains observed on the most under-represented severity class. The approach suggests that generative augmentation may offer a tractable route to improving severity classification on extremely small gait datasets.

## 1. Introduction

Parkinson’s Disease (PD) is a neurological condition primarily affecting the elderly: prevalence rises with age, peaking at 1.9% of individuals aged 80 or older [1]. Age is the primary risk factor, with male sex an additional contributor [1, 2]. Despite the Global Burden of Disease Study confirming over 11.77 million PD cases worldwide in 2021 [2], the availability of clinical data for research and diagnosis remains limited.

PD arises from progressive loss of dopaminergic neurons in the substantia nigra, attributed to mechanisms including alpha-synuclein aggregation, mitochondrial dysfunction and oxidative stress [3, 4]. As approximately 60% of these neurons are lost before symptoms emerge [4] and diagnosis remains imprecise with up to 47% of cases missed in primary care and 25% by non-movement specialists [5], a consistent, automated diagnostic tool would therefore enable earlier and more reliable identification, maximising the window for treatment. The loss of dopaminergic neurons impairs coordination between brain regions, producing motor and non-motor symptoms grouped into four categories: bradykinesia, rigidity, tremor and non-motor disturbances [6].

Bradykinesia (slowness or absence of spontaneous movement) is the most significant as a Parkinsonism diagnosis requires bradykinesia together with either rigidity or tremor [6]. Bradykinesia is observable in gait, which depends directly on muscular control. The gait cycle is divided into stance, when the foot is in contact with the ground, and swing, when it is not; further descriptors such as cadence, walking speed and the degree of bilateral stance overlap build a fuller picture of an individual’s walking pattern [7]. The application of machine learning (ML) to clinical diagnosis and disease monitoring is limited by a fundamental constraint: the scarcity of high-quality, labelled medical datasets. In this study, data scarcity refers to situations in which the number of available labelled subjects is insufficient for reliable training of modern deep-learning models, particularly when the dataset is further divided across multiple disease-severity classes [8, 9]. Small training sets introduce bias and reduce generalisation, preventing reliable deployment in clinical settings [10, 11]. This is particularly acute in progressive neurological conditions such as PD, where patient heterogeneity and the cost of clinical data collection restrict the availability of large, well-characterised datasets.

Slower cadence, reduced stride length and reduced swing time have been consistently reported in PD patients relative to controls [12–15]. On vertical ground reaction force (VGRF) recordings, the characteristic double-peak stance profile (referred to here as the M-shape) flattens with increasing severity as the distinction between peaks diminishes [16, 17]. These differences are sufficiently pronounced for ML classifiers to discriminate PD from control gait: regression models predict MDS-UPDRS III scores from gait features with a mean absolute percentage error of 0.198 [14] and stance-phase force morphology alone supports 90.82% binary classification accuracy [16].

The use of ML classifiers is well-established elsewhere in the PD space too. ML models trained on VGRF data directly, rather than the underlying statistical features, have shown wide success in identification of PD or control gait patterns [18, 19] and detecting clinical subgroups such as patients at elevated fall risk [20]. A range of other data types such as acceleration information from wearables [21–23] or multi-modal methods covering a range of PD-related symptoms [24, 25] have been used to train ML classifiers to simply identify PD or deduce severity, track disease progression or perform early diagnosis of the disease.

This sample size is insufficient to train a deep classifier for PD severity staging, particularly given that Hoehn & Yahr (H&Y) stage 3.0 contains only 10 subjects. Synthetic data augmentation, the generation of artificial training samples from the empirical data distribution, offers a route to expanding the effective dataset and has been shown to improve generalisation across both image [26] and time-series [27] classification tasks, with recent reviews surveying its expanding role across biomedical signal modalities [28, 29].

GAN-based augmentation has been widely adopted in clinical machine learning to address data scarcity. In medical imaging, synthetic samples have raised CNN sensitivity by 7.1 percentage points on liver lesion classification [30] and improved sensitivity and specificity by 2 and 3 percentage points respectively on chest x-ray pneumonia and COVID-19 detection [31]. A review identified fifty further studies relevant to GAN-based medical image augmentation [32], indicating this is a well-studied area within medical research.

The approach extends to one-dimensional biosignals [33]: a review of thirty ECG augmentation studies reports an average accuracy gain of 7% [34] and WGAN-GP augmentation specifically has improved CNN accuracy from 92% to 98.45% on combined ECG and EEG classification [35]. Comparable gains have been reported for GAN-generated photoplethysmography in low-resource diagnostic settings [36] and for personalised glucose time-series synthesis in continuous glucose monitoring [37, 38].

For this study, the synthetic data was generated using a conditional Wasserstein GAN with gradient penalty, termed WGAN-GP [39, 40]. The original generative adversarial network (GAN) framework [41], comprises a generator that maps a noise vector to a synthetic sample and a discriminator that classifies samples as real or generated; class conditioning [42] extends this to allow generation of samples with specified class characteristics, such as gait signals at a given H&Y stage.

A persistent limitation of the standard GAN formulation is mode collapse, in which the generator discovers that producing only a narrow set of plausible outputs is sufficient to fool the discriminator and consequently fails to explore the full target distribution. In a multi-class gait setting, a GAN may converge on a single dominant pattern distinct to one level of severity, while ignoring the full range of severity-dependent variation required for downstream classification.

The Wasserstein GAN [43] addresses this by replacing the Jensen-Shannon divergence used in the original formulation with the Wasserstein distance, which provides meaningful gradients to the generator even when the real and generated distributions do not overlap. The WGAN requires its critic to satisfy a Lipschitz constraint; enforcing this via a gradient penalty rather than the original weight clipping yields substantially improved training stability and reduced hyperparameter sensitivity [44].

Within the PD domain, FoGGAN [45] generated synthetic freezing-of-gait (a paroxysmal motor symptom of PD) sensor data on which a binary classifier maintained 92.09% accuracy, supporting the viability of generative approaches for PD-related signals. GANs have similarly been used to improve detection of PD motor symptom fluctuations in response to medication from wearable accelerometer data [46] and to augment facial expression datasets for PD diagnosis [47]. Generative modelling of gait itself has progressed in parallel through diffusion-based architectures for PD severity assessment [48] and foundation models trained on large-scale human locomotion data [49, 50]. Where data imbalance has been addressed in this presented setting, it has been through conventional means: SMOTE [51] or magnitude- and time-domain transformations of IMU recordings [52], with both studies explicitly identifying generative augmentation as an open research direction.

Although FoGGAN demonstrated the feasibility of GAN-based augmentation for PD freezing-of-gait accelerometer signals [45], its objectives differ substantially from those of the present study. FoGGAN was developed for binary freezing-of-gait classification using accelerometer measurements, whereas the present work focuses on severity-conditioned generation of continuous VGRF gait signals across multiple H&Y stages. In addition, WGAN-GP was selected because the Wasserstein formulation and gradient-penalty regularisation have been shown to provide improved training stability and reduced mode collapse when learning complex continuous signal distributions [43, 44], properties that were considered important for modelling severity-dependent gait progression.

Beyond its application to PD, this work contributes to the broader field of intelligent measurement systems by addressing a common challenge in modern biosensing: the limited availability of representative labelled measurement data. Quantitative gait analysis based on VGRF signals has emerged as an objective measurement approach for assessing motor impairment, disease severity and progression in neurological disorders. Recent measurement-science studies have demonstrated the growing role of wearable sensing, low-cost sensing platforms, biomechanical signal analysis and machine-learning-based measurement systems for gait assessment, human movement characterisation and clinical monitoring [53–56]. Furthermore, generative models are increasingly being investigated within instrumentation and measurement applications for reconstructing and enhancing physiological signals [57]. The proposed multi-conditional WGAN-GP therefore aims not only to improve classification performance but also to support the development of robust data-driven measurement frameworks capable of operating under realistic data-scarcity conditions.

This study therefore addresses two questions. The principal limitations of existing PD gait-analysis approaches and the corresponding contributions of the proposed method are summarised in table A.1. Existing approaches are commonly limited by small datasets, class imbalance and dependence on conventional augmentation methods. The proposed framework addresses these challenges through severity-conditioned synthetic gait generation, enabling evaluation of both binary PD detection and multi-class severity staging under realistic data-scarcity conditions. PD was selected as the target application because clinically labelled gait datasets are typically small, expensive to acquire and highly imbalanced across disease-severity stages, making it a representative test case for evaluating synthetic data generation under extreme data-scarcity conditions. First, can a conditional WGAN-GP generate synthetic VGRF signals that preserve clinically meaningful gait features, such as force profile morphology, stride-timing regularity and bilateral force asymmetry across PD severity stages? Second, can such signals improve the performance of a downstream CNN classifier for PD severity staging when used to augment limited real training data?

## 2. Method: modelling multi-conditional gait signal augmentation

### 2.1. Biomechanical basis of VGRF signals

Let the positive $z$-direction be defined upward for body vertical dynamics. The sum of forces acting on the body in the vertical direction is then given by

$$\sum F_z = ma_z \tag{1}$$

where $m$ is the body mass and $a_z$ is the vertical acceleration of the centre of mass. The two dominant forces acting in the vertical direction are the upward VGRF, $F_{\mathrm{VGRF}}(t)$, and the downward gravitational force, $mg$. This yields:

$$F_{\mathrm{VGRF}}(t) - mg = ma_z(t) \tag{2}$$

or equivalently:

$$F_{\mathrm{VGRF}}(t) = mg + ma_z(t) \tag{3}$$

This expression highlights that deviations of the VGRF from body weight arise from vertical accelerations of the centre of mass. During quiet standing, where $a_z = 0$, the VGRF is equal to body weight. During walking, however, cyclic accelerations of the centre of mass result in time-varying VGRF profiles that typically exhibit a characteristic double-peaked pattern, corresponding to the loading response following heel strike and the propulsive phase preceding toe-off.

Experimentally, the VGRF is obtained by integrating the plantar pressure distribution over the contact area between the foot and the ground. For a distributed pressure field $p(x, y, t)$ acting over the plantar surface $A_{\text{foot}}$, the VGRF may be expressed as:

$$F_{\text{VGRF}}(t) = \iint_{A_{\text{foot}}} p(x, y, t)\, \mathrm{d}A \tag{4}$$

When discrete force sensors are used, as in in-shoe measurement systems, the VGRF can be approximated by summing the forces measured by individual sensors:

$$F_{\text{VGRF}}(t) \approx \sum_{i=1}^{N} F_i(t) \tag{5}$$

where $F_i(t)$ denotes the force recorded by sensor $i$ and $N$ is the total number of sensors.

In addition to instantaneous force magnitudes, the time integral of the VGRF over the stance phase provides the vertical impulse:

$$J_z = \int_{t_{\text{HS}}}^{t_{\text{TO}}} F_{\text{VGRF}}(t)\, \mathrm{d}t \tag{6}$$

which governs changes in the vertical momentum of the body. Alterations in the magnitude, timing, and spatial distribution of the VGRF therefore reflect changes in gait mechanics, loading control, and neuromuscular coordination, and provide a physically interpretable basis for gait analysis.

### 2.2. Multi-conditional WGAN-GP formulation

Let $\mathbf{x}$ be the real 1D VGRF gait signal window. Let $\mathbf{z} \sim p_{\mathbf{z}}$ be the latent noise vector. The latent vector is sampled from a standard multivariate normal distribution, $\mathbf{z} \sim \mathcal{N}(0, I)$, with dimensionality 100. The use of a zero-mean unit-variance Gaussian prior follows standard GAN practice and provides a continuous latent space from which the generator can synthesise diverse gait signals. Let $c_d$ be the discrete clinical condition (e.g. H&Y stage). Let $c_c$ be the continuous physiological condition (e.g. normalised body weight). Let $\mathbf{c} = [c_d, c_c]$ be the combined multi-conditioning vector. The objective function consists of the standard Wasserstein adversarial loss [43] plus the conditional gradient penalty term [44].

$$\begin{aligned} \min_{G} \max_{D} \mathcal{L}_{\text{MC-WGAN-GP}}(D, G) = {} & \mathbb{E}_{\mathbf{x} \sim p_{\text{data}}} [D(\mathbf{x} \mid \mathbf{c})] \\ & - \mathbb{E}_{\mathbf{z} \sim p_{\mathbf{z}}} [D(G(\mathbf{z} \mid \mathbf{c}) \mid \mathbf{c})] - \lambda \mathcal{L}_{\text{GP}}(D) \end{aligned} \tag{7}$$

Where the Multi-Conditional Gradient Penalty ($\mathcal{L}_{\text{GP}}$) is formulated by interpolating between the real signal $\mathbf{x}$ and the generated signal $\hat{\mathbf{x}} = G(\mathbf{z} \mid \mathbf{c})$ under identical conditioning $\mathbf{c}$:

$$\mathcal{L}_{\text{GP}}(D) = \mathbb{E}_{\tilde{\boldsymbol{x}} \sim p_{\tilde{\boldsymbol{x}}}} \left[ \left( \left\| \nabla_{\tilde{\boldsymbol{x}}} D(\tilde{\boldsymbol{x}} \mid \boldsymbol{c}) \right\|_2 - 1 \right)^2 \right] \tag{8}$$

Where the interpolated data point is defined using a random uniform scalar $\epsilon \sim U(0, 1)$:

$$\tilde{\boldsymbol{x}} = \epsilon \boldsymbol{x} + (1 - \epsilon)\, G(\boldsymbol{z} \mid \boldsymbol{c}) \tag{9}$$

## 3. Proposed network architecture for the PhyioNet dataset

The PhysioNet Gait in PD dataset [58] provides VGRF recordings from 93 PD patients and 72 healthy controls, with each subject scored on three severity scales: H&Y, Unified PD Rating Scale (UPDRS) and its motor subscale UPDRSM. The H&Y scale assigns patients to discrete stages of increasing motor dysfunction (table A.2); the present dataset spans stages 2.0, 2.5 and 3.0. UPDRS provides a continuous score between 0 and 260 derived from clinician-rated assessment of 65 motor and non-motor symptoms [59]. Specifically, it consolidates VGRF recordings from three separate studies, sampled at 100 Hz from eight force-resistive sensors per foot embedded in an insole, with subjects walking at preferred pace for approximately two minutes. Two summed total-force channels (Left, Right) are provided per foot. The effect of reducing the original sixteen sensor signals to two total-force channels is illustrated in figure A.1. The dataset comprises 305 recordings from 93 idiopathic PD patients and 72 healthy controls (some subjects recorded multiple times).

H&Y staging is adopted as the primary severity measure in this study: its discrete ordinal stages map directly to a multi-class classification framework and reflect the progressive motor impairment observable in gait. The dataset spans stages 2.0, 2.5 and 3.0, giving three PD severity classes alongside healthy controls (full samples per class breakdown in figure A.2).

Windows were aligned to begin at right-foot heel-strike, identified by locating a zero-force region in the Right channel (indicating swing phase) followed by a rise above a 50 N threshold, then stepping back to the last zero-force sample before the rise. This ensured each window began at the precise heel-strike transition, removing phase randomness that would otherwise have hindered the GAN’s ability to learn coherent temporal patterns. Windows were extracted sequentially with $\sim$75% overlap, with the next window beginning at the first right-foot heel-strike after a step size of 300 samples, rather than placing windows at arbitrary positions. Each window contained 1201 samples, corresponding to approximately 12 s of walking data at the 100 Hz sampling frequency. This duration is selected to capture multiple consecutive gait cycles while remaining short enough to generate a large number of training samples from each recording. Requiring multiple gait cycles within a window also enabled reliable estimation of stride-regularity, variability and temporal gait features used throughout the analysis. The window length additionally matches the input dimensionality used for both the WGAN-GP and downstream CNN architectures. Each window is normalised independently using min-max scaling applied separately to the Left and Right VGRF channels.

Two quality filters were applied. Windows containing fewer than four stance phases for either foot were rejected, ensuring sufficient gait cycles for meaningful feature representation. Stride regularity was then assessed by comparing the maximum stance duration to the within-window median independently for each foot; windows in which the maximum exceeded 1.7 times the median were dismissed as containing a probable gait interruption (stumble or pause) unrepresentative of steady-state walking. Together these filters removed 886 windows, reducing the dataset from 8098 to 7212 (a full breakdown of each layer is provided in table A.3). Although the dataset contains only 165 subjects, the window-extraction procedure produced 7212 quality-controlled gait windows suitable for model training (table A.3). The GAN therefore operates in a setting characterised by limited subject diversity rather than a limited number of training samples, providing sufficient observations to learn window-level gait dynamics while retaining the clinically realistic constraints of a small cohort study. Each window was then normalised. The minimum and maximum values used for normalisation were computed from the real training dataset and subsequently applied consistently to both real and synthetic signals.

### 3.1. Gait feature extraction and statistical analysis

Thirty-six features were extracted from each window across six domains: temporal, force profile, M-shape morphology, stride-to-stride variability, asymmetry and frequency. Full feature definitions are given in table A.4.

Two complementary non-parametric tests were used, chosen in preference to their parametric equivalents because several features violated the normality assumption. A Kruskal–Wallis $H$-test assessed whether feature distributions differed across the four H&Y groups (Control, 2.0, 2.5, 3.0). A Spearman rank correlation ($\rho$) between feature value and ordinal H&Y stage was computed on PD patients only (H&Y $\geqslant 2.0$, corresponding to all PD severity stages present in the dataset), capturing severity-dependent monotonic progression within the disease rather than the healthy-vs-PD contrast already captured by Kruskal–Wallis.

Testing thirty-six features across two tests produces seventy-two $p$-values, at $\alpha = 0.05$ roughly 3–4 would appear significant by chance alone. To resolve this the Benjamini–Hochberg procedure was applied independently to each test to control the false discovery rate at 5% and features were retained only where both adjusted $p$-values fell below 0.05.

### 3.2. cGAN architecture

The WGAN-GP comprises a generator and a critic, each with a distinct architecture. The generator takes three inputs: a 100-dimensional noise vector, an integer H&Y class label and the subject’s normalised body weight (min–max scaled to [0, 1]). Body weight was included as a continuous conditioning input because VGRF amplitudes scale approximately linearly with mass; without it, the generator cannot produce force magnitudes consistent with subject physiology. The noise vector is projected to a $1024 \times 4$ spatial map via a fully-connected layer. The class label is embedded into a 100-dimensional vector, concatenated with the weight scalar and projected to a $1 \times 4$ map. The two maps are concatenated channel-wise to give a $1025 \times 4$ input, which is upsampled through five 1D transposed-convolution layers to a $2 \times 1201$ output matching the Left and Right VGRF channels. Here, the dimension of size 2 corresponds to the Left and Right VGRF channels, while 1201 denotes the temporal length of each signal window. Each layer except the last applies batch normalisation and ReLU activation. A full breakdown of each layer is in table A.5. These properties were particularly important for the present application, as the PhysioNet dataset contains relatively few samples and substantial class imbalance across H&Y stages (figure A.2). The use of a WGAN-GP therefore aimed to improve training stability and distributional coverage relative to conventional GAN formulations, while maintaining faithful generation of clinically relevant gait characteristics. The resulting generator and critic architectures are summarised in tables A.6 and A.7, with training behaviour under different gradient-penalty settings shown in figure A.8 and figure A.9.

The critic takes the 2-channel signal together with the same conditioning inputs. The class embedding and weight scalar are projected to a $1 \times 1201$ map and concatenated channel-wise with the input, giving a $3 \times 1201$ array, which is downsampled through five 1D convolutional layers to a single scalar score. A full breakdown of each layer is provided in table A.6.

Two design choices follow standard WGAN-GP practice [44]. Batch normalisation is omitted from the critic because it introduces inter-sample dependencies within each mini-batch, invalidating the per-sample gradient computation on which the gradient penalty relies. LeakyReLU (slope 0.2) replaces ReLU to maintain a non-zero gradient for negative pre-activations, ensuring the critic propagates informative gradients to the generator throughout training.

### 3.3. cGAN training

Training was performed adversarially under the Wasserstein loss [43]: the critic was trained to maximise the difference between its mean scores on real and generated signals, the generator to maximise the critic's mean score on its outputs. Both networks were optimised with Adam [60] (learning rate 0.0001, $beta_1 = 0.0$, $beta_2 = 0.9$); the zero first-moment momentum term is recommended for WGAN-GP because momentum in the critic can destabilise the multi-step inner loop [44]. Convolutional and linear weights were initialised using Xavier uniform [61] with zero biases. Mini-batches of size 16 were used, constrained by the dataset size as larger batches produced too few iterations per epoch for stable gradient estimates.

The critic-to-generator update ratio was reduced from five to three ($n$-critic $= 3$); at $n$-critic $= 5$ the small number of batches per epoch caused the critic to dominate. Second, the gradient penalty coefficient $\lambda$ was progressively increased from 10 to 30 to 75. The final value of $\lambda = 75$ was selected empirically based on training stability, using the critic-score behaviour and Wasserstein-distance convergence shown in figure A.3 as the primary selection criteria; lower values produced excessively large critic scores indicative of insufficient enforcement of the Lipschitz constraint. As shown in figure A.3, the rolling Wasserstein distance average estimate remained broadly stable across all three settings but the mean critic scores on real and generated samples diverged in absolute magnitude at $\lambda = 10$ and $\lambda = 30$, exceeding 500 in the former case, indicating that the critic had identified scoring functions with steep gradients that preserved the distance metric while violating the intended Lipschitz constraint. Increasing $\lambda$ to 75 enforced a stronger penalty on the gradient norm, restoring bounded critic scores (within approximately 100) without altering the qualitative behaviour of the Wasserstein estimate.

The final $\lambda = 75$ model was subsequently trained for an additional 4000 epochs (5000 total); training dynamics over this full run are shown in figure A.4, and final hyperparameters are summarised in table A.7.

Generated signals were de-normalised, then cleaned in two steps: negative force values were clipped to zero (VGRF cannot be negative) and the signal was passed through a 4th-order Butterworth low-pass filter to remove high-frequency noise while preserving all clinically relevant features. A 10 Hz cut-off was chosen as harmonic analysis has shown frequencies below this value contain 98% of power in gait signals [62].

The two quality filters applied to real data during preprocessing were then applied to the synthetic windows: any window in which the maximum stride time exceeded 1.7 times the within-window median or contained fewer than four stance phases in either foot was rejected.

### 3.4. Synthetic signal evaluation

Trend preservation is assessed by repeating the Kruskal–Wallis and PD-only Spearman analyses on synthetic data and comparing the resulting H-statistics and Spearman coefficients to their real-data counterparts. A feature was considered to preserve the severity gradient if the synthetic Spearman correlation shared the same sign as the corresponding real-data correlation and differed in magnitude by less than 0.1. Per-class medians were additionally inspected to verify that the ordering of feature values across

H&Y stages was reproduced. Spearman coefficients for real and synthetic data are reported in table A.8, while median trends are shown in figure 3.

Distributional match was assessed using the Wasserstein distance between real and synthetic feature distributions, computed independently for each significant feature at each H&Y class. To allow comparison across features with different scales, each distance was normalised by the standard deviation of the corresponding real-data distribution. Normalised distances were interpreted qualitatively using four fidelity bands: Very close ($< 0.25$), Close (0.25–0.5), Moderate (0.5–1.0) and Distant ($> 1.0$).

### 3.5. PD classifier convolutional neural network architecture

Two CNNs were used: one for binary classification (Control vs PD) and one for four-class H&Y staging (Control, H&Y 2.0, 2.5, 3.0). Both share an architecture (table A.9) of three convolutional blocks followed by a fully-connected head, taking the two-channel Left/Right signal as input and differ only in the output dimension of the final linear layer (2 vs 4). Outputs are raw logits, with softmax applied post-hoc. Both networks were optimised with Adam. Recurrent architectures such as long short-term memory networks (LSTMs), and self-attention models such as transformers were considered but dismissed: both have substantially higher parameter counts and benefit from training sets at least an order of magnitude larger than the $\sim$7200 windows available here

Configurations and results are shown in table A.10. All were trained for up to 300 epochs with early-stopping patience of 25; in every case, training terminated between epochs 26 and 30, indicating the model was not limited by capacity or optimisation but by the inherent difficulty of the task. Accuracies clustered within a narrow 26.9%–31.8% band, with substantially overlapping error bars across all settings; no configuration meaningfully outperformed the others. The wider-model configuration was nonetheless selected for downstream experiments as it produced the highest mean accuracy.

### 3.6. Experimental setup and evaluation

CNN performance was evaluated under each training condition using subject-level GroupKFold cross-validation with three folds, repeated ten times. Subject-level splitting was used in preference to window-level splitting because multiple windows from the same subject are highly correlated; window-level assignment caused training and validation to draw from the same individuals, producing a form of data leakage that inflated accuracy above 99% in preliminary testing.

Two classification tasks were evaluated: four-class H&Y staging (Control, H&Y 2.0, 2.5, 3.0) and binary PD detection (Control vs PD). Both used identical hyperparameters and architecture (apart from the final layer dimension) to allow direct comparison across tasks.

Four training conditions were evaluated for each task: real data only, real data augmented with classic time-series perturbations, synthetic data only (TSTR), and a combined real-plus-synthetic dataset. The classic time-series augmentation methods evaluated included random jittering, amplitude scaling, magnitude warping, time warping and random time-scaling, with only the latter retained for the final experiments due to its superior performance relative to the alternative perturbation methods. In every condition the CNN was evaluated on real data, with subject-level splits maintained wherever real training data was used. Synthetic data volumes were chosen to provide class-balanced training sets (distribution in table A.11).

Of the classic augmentation methods tested, only random time-series scaling was retained: jitter, amplitude scaling and magnitude- and time-warping all degraded accuracy far below the real-only baseline. These are consistent with each method interfering with class-discriminative structure: jitter introduces high-frequency content absent from the low-pass-filtered signals, amplitude scaling randomises the force magnitudes that correlate with severity and warping distorts gait-cycle morphology. Time-scaling about the origin preserved the heel-strike phase alignment imposed during window extraction while introducing realistic cadence variation and was therefore retained as the sole augmentation.

## 4. Signal results and classification

The characterisation of severity-discriminative gait features in the real data establishes the ground truth against which synthetic signals are subsequently evaluated. Thirty-six features are extracted from each window spanning temporal, force, M-shape morphology, variability, asymmetry and frequency-domain categories. Two non-parametric tests are applied: a Kruskal–Wallis $H$-test across all four classes (Control, H&Y 2.0, 2.5, 3.0) and a Spearman rank correlation between feature value and ordinal H&Y stage on PD-only signals. The PD-only Spearman test imposes a stricter criterion than Kruskal–Wallis, distinguishing features that merely separate PD from controls from those that track severity within the disease.

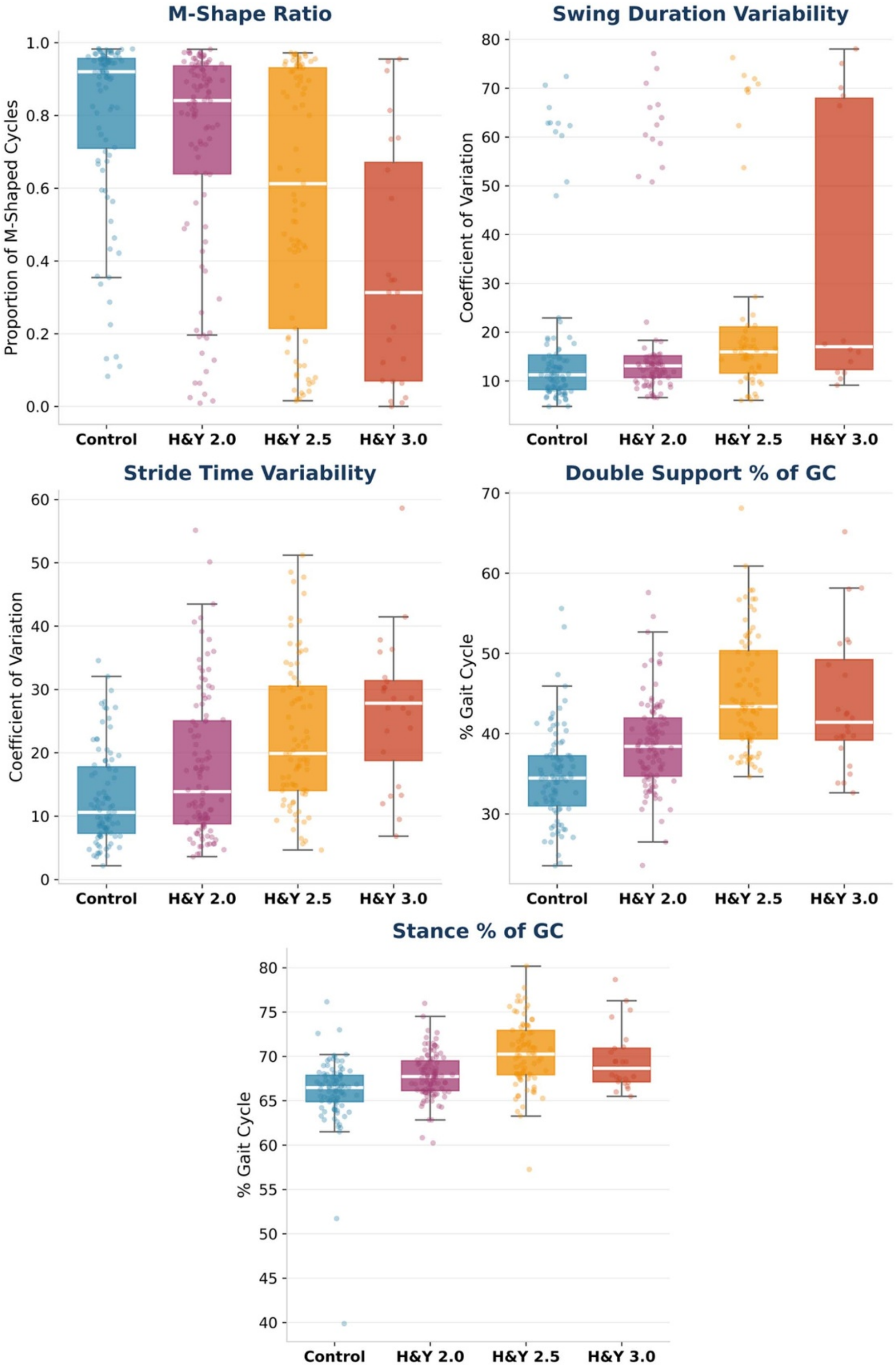

**Figure 1.** Real gait features by H&Y stage.

The Benjamini–Hochberg procedure is applied to control the false discovery rate at 5%, with features retained only where adjusted $p$-values from both tests fell below 0.05. Sixteen features passed Kruskal–Wallis and five passed Spearman; all five Spearman-significant features also satisfied Kruskal–Wallis. Their features are presented in table A.12 and results for all thirty-six candidates are given in supporting material link in Data Availability.

The five retained features are shown in figure 1. Although the temporal features are expressed as percentages of the gait cycle and the variability features as coefficients of variation, the M-shape ratio directly reflects changes in VGRF force-profile morphology. The M-shape ratio exhibited the largest dynamic range, with median values declining from 0.90 in controls to 0.32 at H&Y 3.0, consistent with progressive flattening of the bimodal VGRF profile due to reduced push-off force and shuffling at advanced stages. Stance and double-support percentages of the gait cycle rose steadily from Control to H&Y 2.5 before falling slightly at H&Y 3.0, reflecting increased reliance on bilateral stance for stability and reduced step length as motor control deteriorates. Both variability measures rose monotonically across stages, consistent with the loss of rhythmic control characteristic of parkinsonian gait.

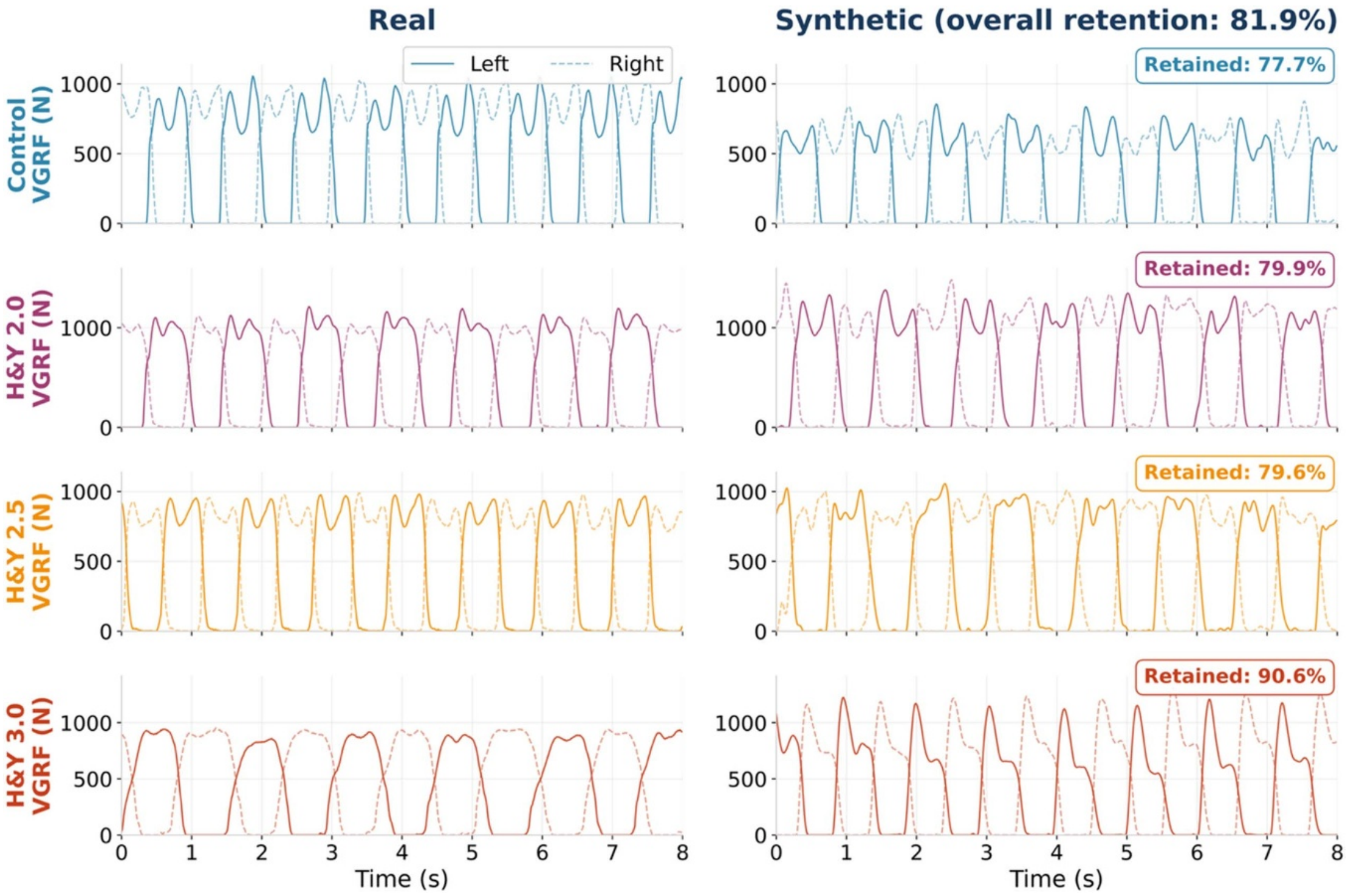

**Figure 2.** Real and synthetic signal samples from Each H&Y class with post-heneration filtering retention rates per class.

Together, these features capture three complementary aspects of PD gait: reduced force modulation (M-shape ratio), altered temporal balance (stance and double support) and diminished rhythmic stability (variability). These are the ground-truth trends the cGAN must reproduce in synthetic signals.

## 4.1. Synthetic signal quality

Following the training of the WGAN-GP model, synthetic signals are assessed for clinical coherence with real gait data through visual, statistical and signal-level inspection.

The first indication of coherence emerged during post-generation filtering. The filter, designed to remove synthetic windows containing one or more abnormally long stance phases, retained 81.9% of generated signals overall (figure 2). The elevated 90.6% retention at H&Y 3.0 reflects the $3\times$ oversampling of this class during training.

Figure 2 also shows representative real and synthetic windows per class. Both control samples display consistent, strong M-shaped stance phases at differing amplitudes. As severity increases, between-step variation in the VGRF profile grows and the M-shape progressively flattens, disappearing entirely in the most severe real H&Y 3.0 example. These qualitative trends are mirrored in the synthetic windows.

Trend preservation is assessed by recomputing Spearman correlations on synthetic data and comparing per-class medians (table A.8, figure 3). Of the five significant features, only the M-shape ratio preserves the severity gradient, with correct polarity and slightly stronger magnitude than on real data ($\rho_{\text{real}} = -0.28$, $\rho_{\text{syn}} = -0.35$). The remaining four features showed synthetic Spearman coefficients of opposite sign to the real values.

Per-class medians reveal two distinct failure modes among these features. The temporal features (stance and double-support percentages) reproduce the real severity gradient from Control through H&Y 2.5 but overshoot at H&Y 3.0, decreasing too abruptly when the gradient reverses; Spearman’s $\rho$ unfairly penalises this late-stage reversal, producing near-zero correlations despite earlier trend preservation.

The variability features (stride and swing duration coefficients of variation) remain nearly flat across all synthetic classes, whereas real medians rise monotonically, with particular divergence for swing duration variability, where the real H&Y 3.0 median (72%) far exceeds the synthetic value (13%).

Taken together, the cGAN preserves the force-shape gradient fully, preserves timing-based gradients up to moderate severity and fails to reproduce severity-dependent variability at any stage. Distributional match between real and synthetic feature distributions was assessed per feature per class using the Wasserstein distance normalised by the real-data standard deviation (heat map: figure A.5). Of twenty feature–class combinations, thirteen (65%) fell within the ‘Very close’ or ‘Close’ bands; four were ‘Moderate’ and three ‘Distant’.

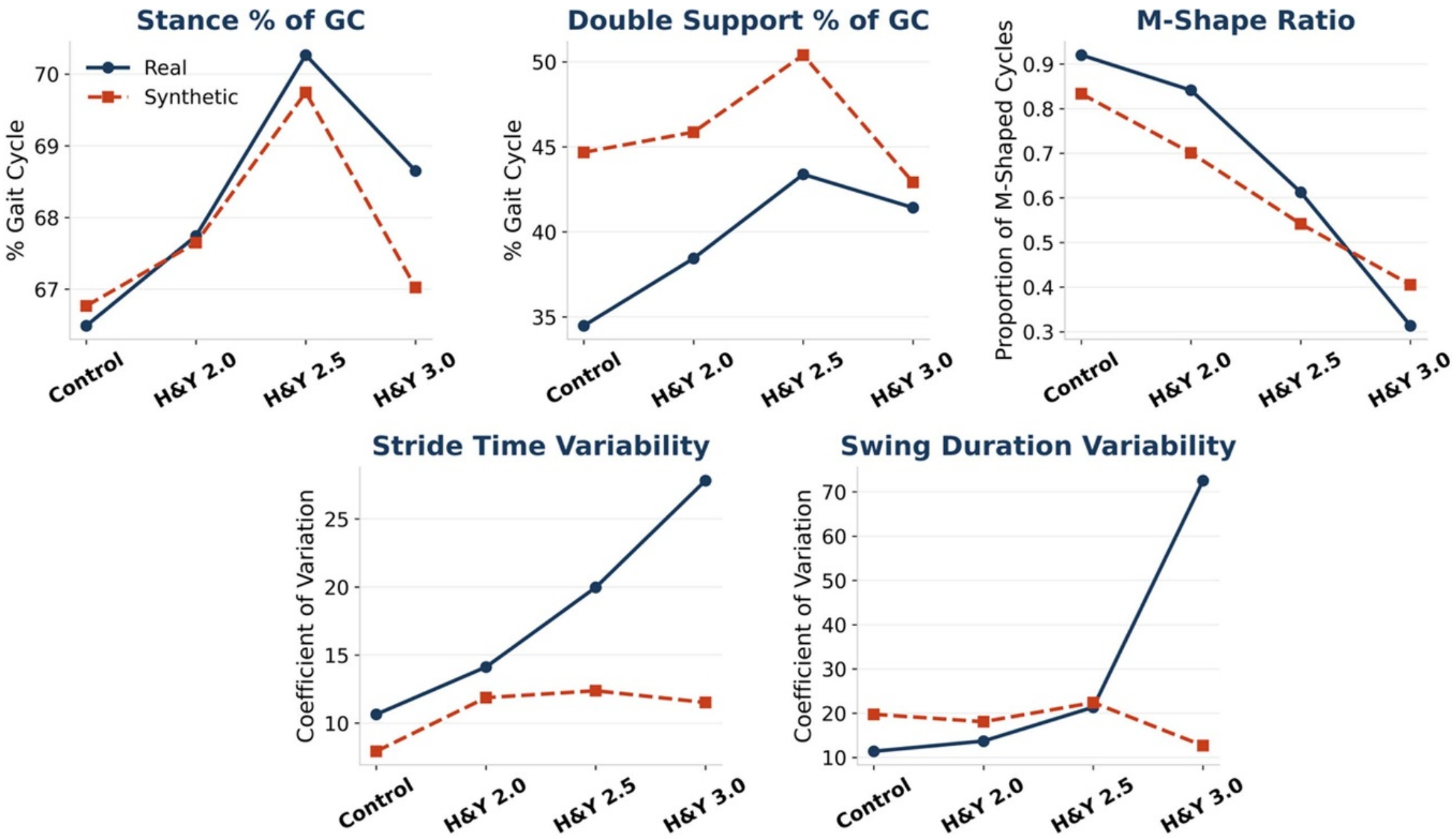

**Figure 3.** Real and synthetic feature medians by H&Y Stage.

Three patterns emerge. The M-shape ratio shows uniformly high fidelity across all four classes (0.26–0.44, all Close), consistent with its full trend preservation. The two variability features degrade progressively with severity, reaching Distant at H&Y 3.0 for stride time (1.15) and Moderate for swing duration (1.00), matching the severe class imbalance in the H&Y 3.0 training set ($n = 534$ windows vs $\leqslant 1625$ for other classes), which limited the model’s exposure to severe-stage data. Double support shows the reverse pattern: fidelity is worst at Control (2.13) and H&Y 2.0 (1.73) and improves with severity, indicating a feature-specific modelling limitation in which the synthetic distribution at lower severities does not span the full real-data range, rather than a class imbalance effect.

Across features, distributional fidelity is therefore strongest for M-shape ratio and temporal stance metrics, weakest for coefficient-of-variation features at severe H&Y stages and mixed for Double Support percentage of gait.

Signal-level analyses examines spectral, temporal and morphological features directly to assess whether the cGAN preserved the underlying structure of real gait signals (figure 4). Power spectral density, autocorrelation and averaged gait cycle profiles are computed per class on both real and synthetic data.

The Power Spectral Density (PSD) analysis confirms accurate reproduction of dominant stride frequency ($\sim$1 Hz) and harmonic structure across classes, including class-dependent features such as the third-harmonic attenuation near 2.8 Hz with increasing severity and the H&Y 3.0 power dip at 4.2 Hz. Autocorrelation profiles match per class, with the reduced first- and second-peak amplitudes at higher severities reproducing the loss of stride-to-stride rhythmicity characteristic of advanced PD. Notably, this analysis indicates that synthetic signals contain appropriate stride-to-stride variability at the signal level, suggesting that the apparent failure of the coefficient-of-variation features reflects limitations in estimating these quantities from short ($\sim$12 s) windows rather than a generative failure. Averaged gait cycle profiles show progressive M-shape flattening with severity on both real and synthetic data, corroborating the feature-level result for M-shape ratio from the waveform perspective.

Generated curves closely track real curves across all three analyses, with class-dependent differences in harmonic amplitude (PSD), rhythmic decay (autocorrelation) and M-shape morphology (averaged gait cycle) all reproduced on synthetic data.

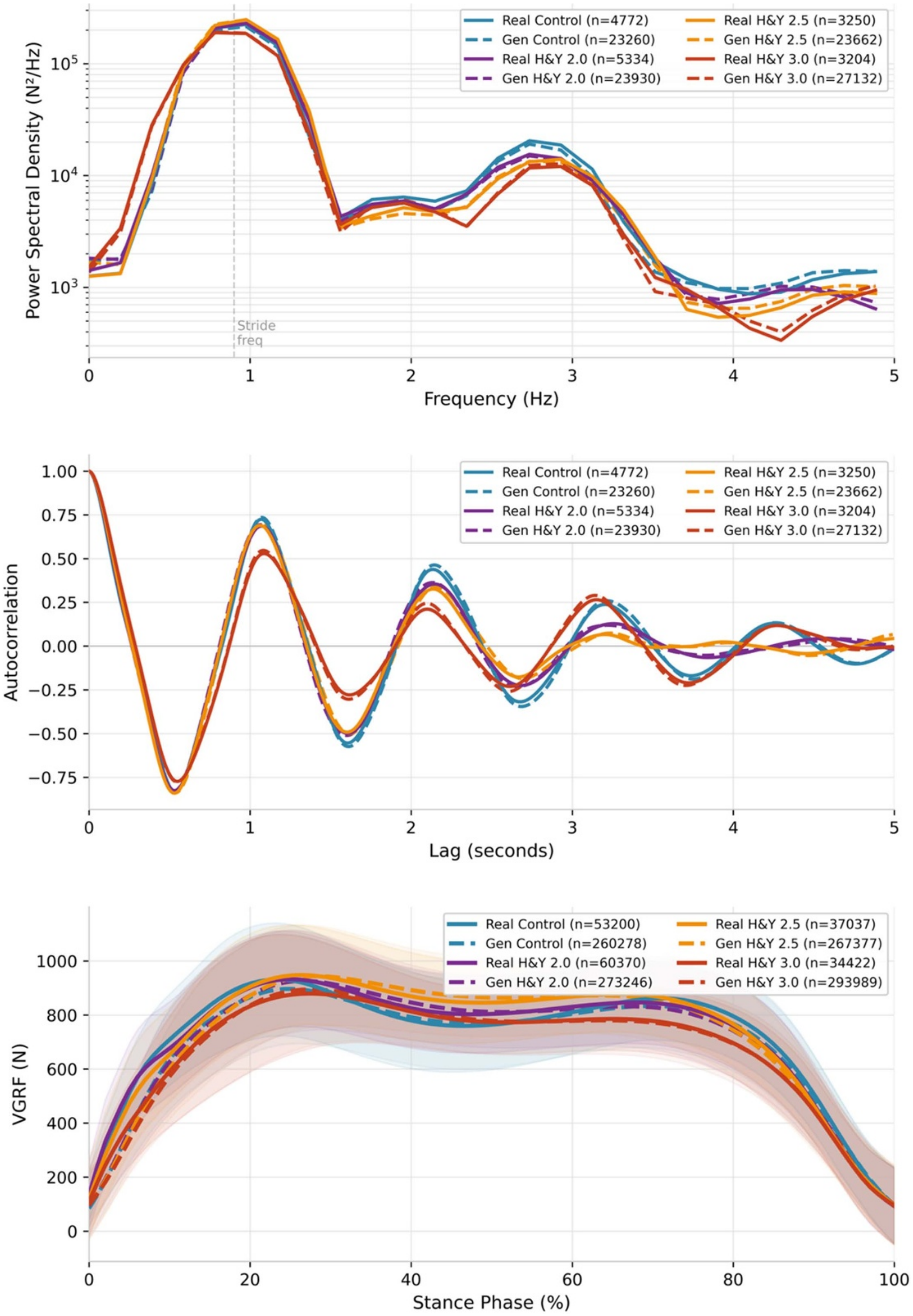

**Figure 4.** Real and synthetic signal-level analysis.

### 4.2. Classifier baseline performance on real data

Convolutional Neural Network performance is evaluated under both binary (Control vs PD) and four-class (Control, H&Y 2.0, 2.5, 3.0) formulations trained on real VGRF data alone to establish baselines against which augmentation conditions are later compared. All results are reported over ten repeats of subject-level three-fold cross-validation.

In the binary configuration, the CNN achieves a mean accuracy of $64.6 \pm 9.7\%$ across the ten repeats (figure 5). The confusion matrix reveals markedly asymmetric per-class performance: 71.2% of PD windows were correctly classified, compared with 51.3% of Control windows.

Under the four-class formulation, mean accuracy fell to $31.8 \pm 8.2\%$, only marginally above the 25% chance baseline. No class was recovered above 43.5% recall, with diagonal values decreasing from Control (43.5%) through H&Y 2.0 (31.5%), H&Y 2.5 (17.7%) and H&Y 3.0 (24.2%) – additional per-class recall plot: figure A.6. H&Y 2.5 showing the lowest recall despite containing approximately three times as many windows as H&Y 3.0 ($n = 1625$ vs $n = 534$) indicates that class frequency alone does not determine per-class performance.

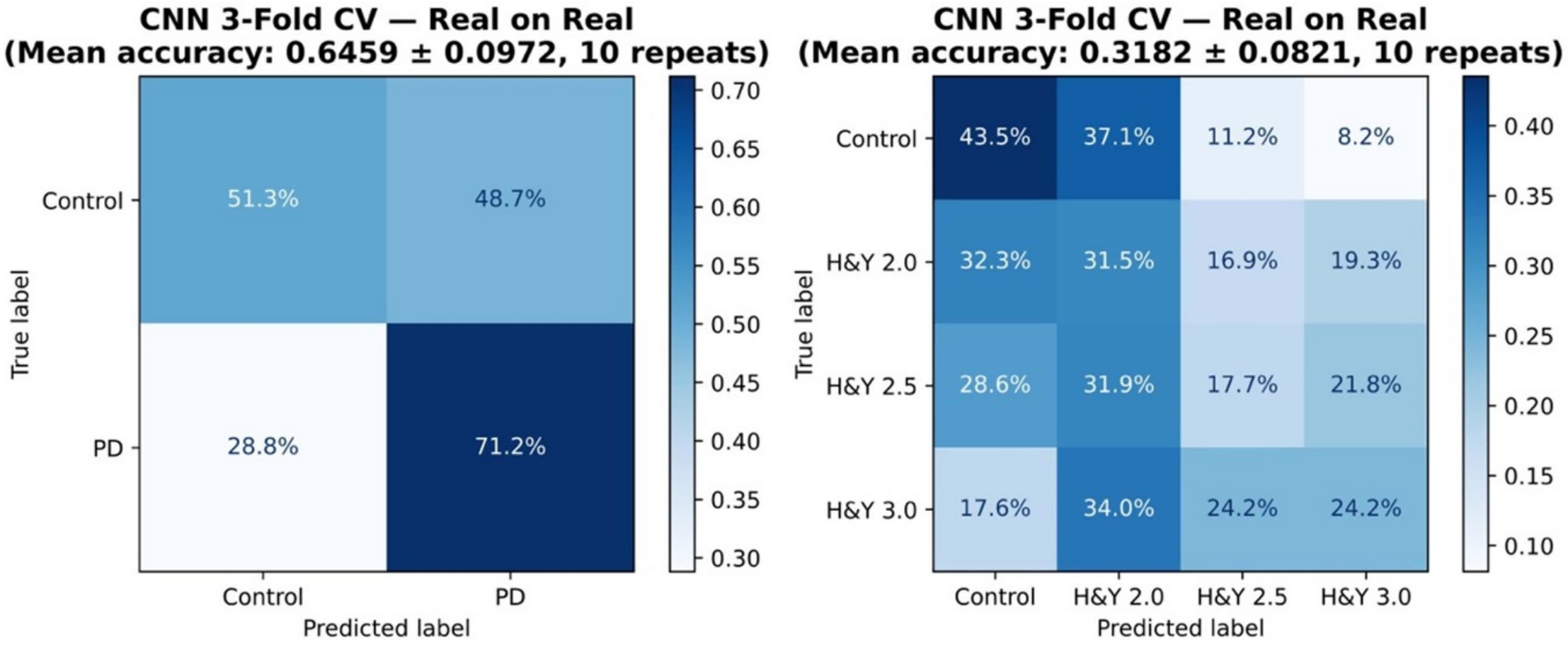

**Figure 5.** Convolutional neural network 3-fold CV confusion matrices: Real on Real—Binary (left plot), Four-Class (right plot).

Off-diagonal mass was concentrated in the two lower-severity columns, with windows from PD patients disproportionately misassigned to Control and H&Y 2.0, whereas confusions into H&Y 2.5 and H&Y 3.0 were comparatively rare across all true classes. This distribution indicates the classifier provides no useful information about the more severe H&Y classes beyond a bias toward lower-severity predictions.

To verify that the near-chance four-class result reflects an intrinsic property of the task rather than a poorly chosen training configuration, the classifier is retrained under six alternative settings spanning model width, training length, learning rate, batch size and regularisation strength. All seven produced mean accuracies between 26.9% and 31.8%, a spread of approximately five percentage points (full results shown in figure A.7). One-standard-deviation intervals overlap across all configurations and every configuration lies within roughly one standard deviation of the 25% chance line. The widest model achieved the highest mean (31.8%) and the narrowest the lowest (26.9%), but no configuration materially separated itself from chance. To determine whether the limited baseline performance arose from the selected CNN architecture or from constraints imposed by the available training data, additional experiments were performed using alternative classifiers, including a lightweight LSTM, Random Forest and Support Vector Machine. Results are shown in figures A.8–A.11. Figure A.8 compares overall classification accuracy across models, while figure A.9 presents the corresponding per-class recall rates. Across all architectures, the performance remained relatively modest and no model provided reliable classification of the more severe H&Y stages, suggesting that the principal limitation arises from the dataset rather than model selection alone.

### 4.3. Effect of synthetic data augmentation on binary classifier performance

Binary classifier performance is evaluated across four training conditions: real-only, real augmented with classic time-series perturbations, synthetic-only (TSTR—Train on Synthetic, Test on Real) and real combined with synthetic windows. The TSTR condition uses no real training data and therefore does not require subject-level splits; all other conditions follow the cross-validation protocol used for the baseline.

Mean classification accuracies are shown in figure 6. Classic augmentation produces a small reduction over the real-only baseline ($64.6 \pm 9.7\% \rightarrow 62.7 \pm 9.7\%$). Both synthetic-data conditions substantially exceed these baselines: TSTR achieved $84.7 \pm 0.6\%$ and the real-plus-synthetic condition $85.3 \pm 5.3\%$, corresponding to absolute improvements of 20.1 and 20.7 percentage points over real-only respectively. The two synthetic-data conditions performed within 0.6 percentage points of one another, with real-plus-synthetic marginally higher.

The confusion matrices (figure 7) show that per-class recall drives these differences (additional plot: figure A.10). Under the real-only baseline, Control and PD recalls were 51.3% and 71.2% respectively, a $\sim$20-point asymmetry favouring PD. Classic augmentation collapsed Control recall to 35.3% (below the 50% binary-chance level) while raising PD recall to 76.2%, widening the asymmetry to $\sim$41 points. Both synthetic-data conditions raised both classes recall substantially above the baseline: TSTR achieved 70.6% Control and 91.6% PD recall and the real-plus-synthetic condition 76.0% Control and 89.9% PD recall. The Control/PD asymmetry under TSTR (21 points) approximately matches the real-only baseline; under real-plus-synthetic ($\sim$14 points) it is reduced.

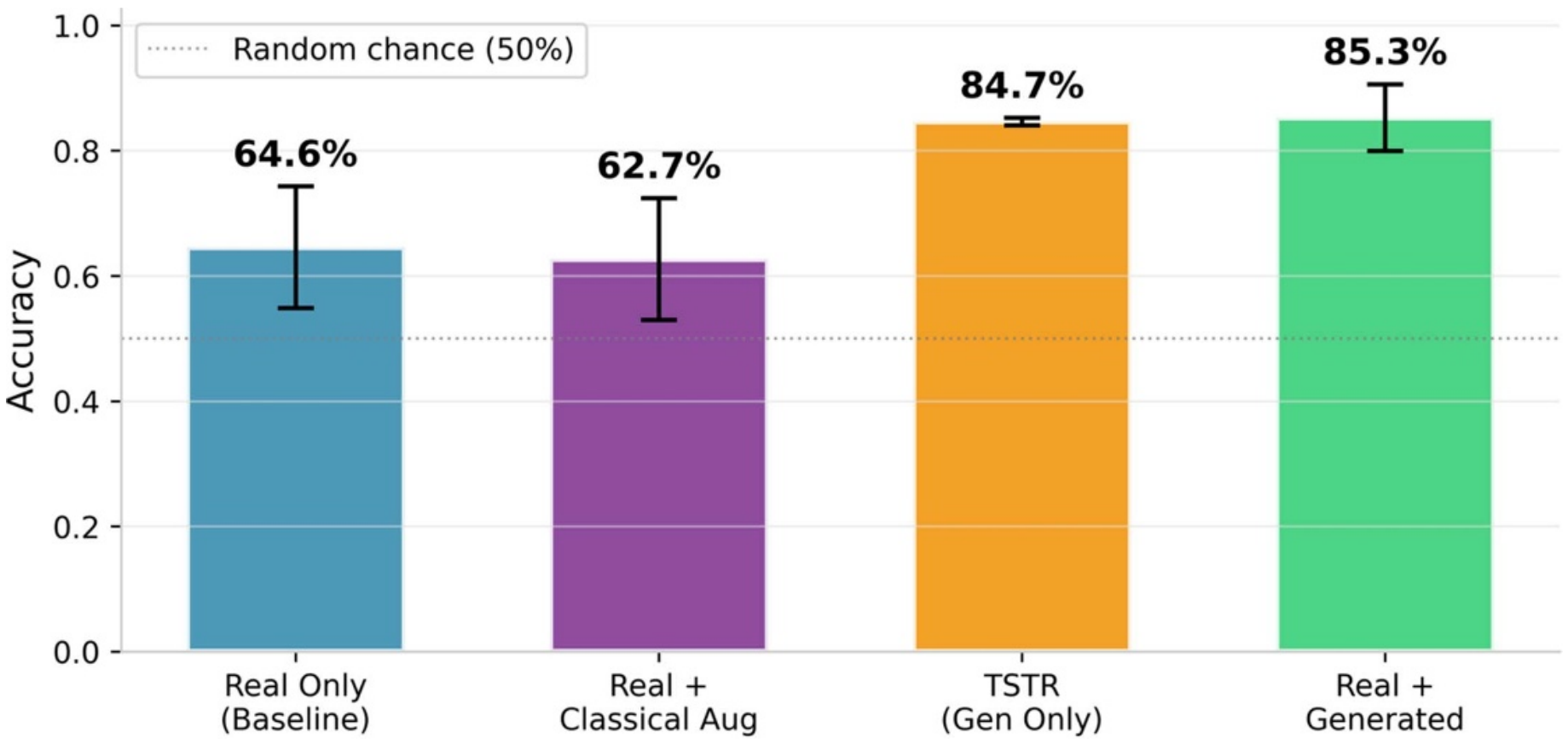

**Figure 6.** Binary PD detection CNN accuracy (Subject level splits, averaged across 10 repeats).

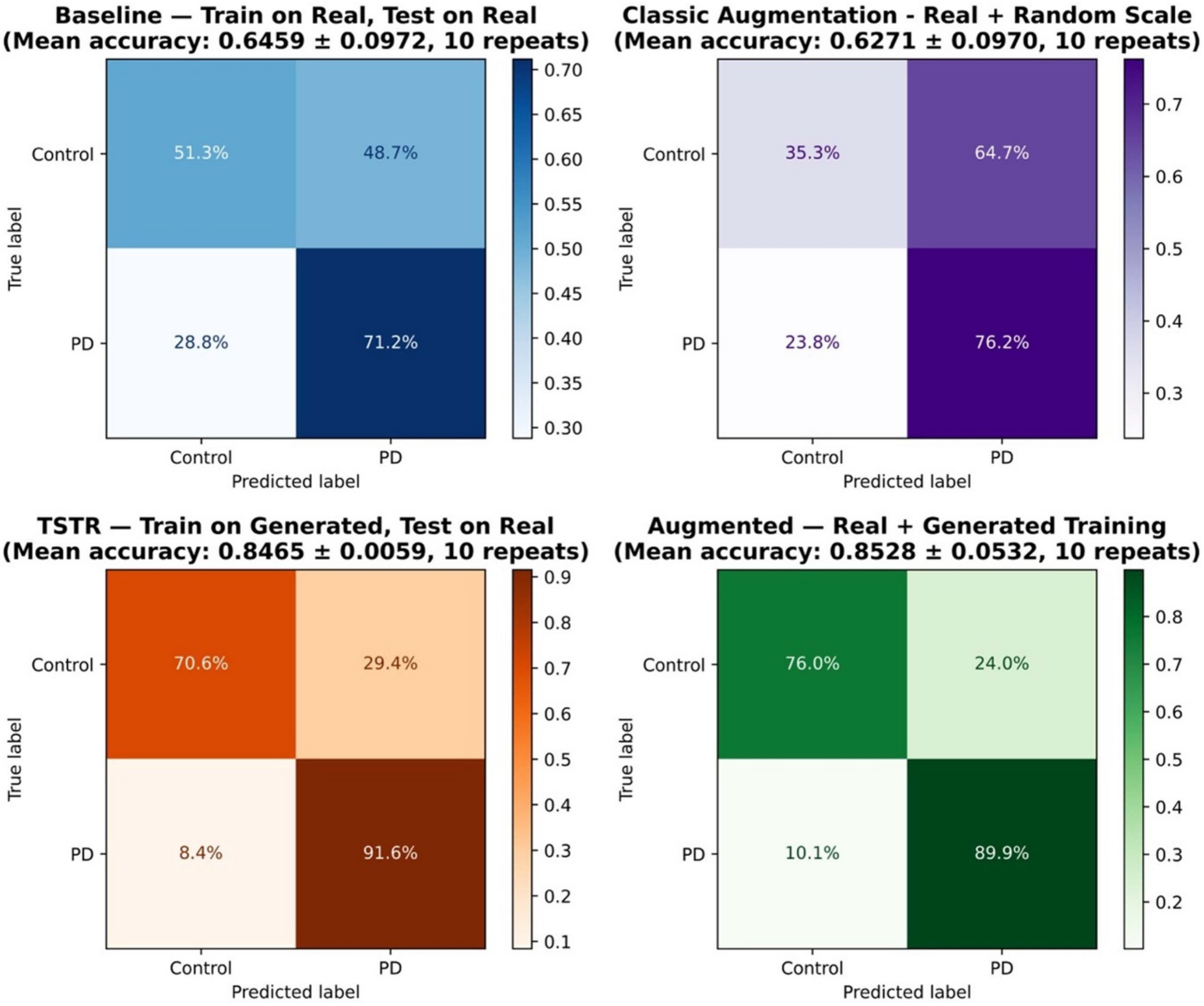

**Figure 7.** Binary PD detection CNN 3-fold CV confusion matrices with all Training configurations.

### 4.4. Effect of synthetic data augmentation on four-class classifier performance

The same evaluation is repeated for the four-class H&Y staging task. Under the four-class task, classic augmentation produces no improvement over the real-only baseline; mean accuracy decreased slightly from $31.8\% \pm 8.2\%$ to $29.5\% \pm 6.6\%$ (figure 8), both within approximately one standard deviation of the 25% chance level. The synthetic-data conditions, by contrast, produce large improvements: TSTR achieved $77.1\% \pm 0.5\%$ and the real-plus-synthetic condition $76.3\% \pm 4.4\%$, absolute gains of 45.3 and 44.5 percentage points over real-only respectively. As in the binary task, the two synthetic-data conditions performed within one percentage point of one another.

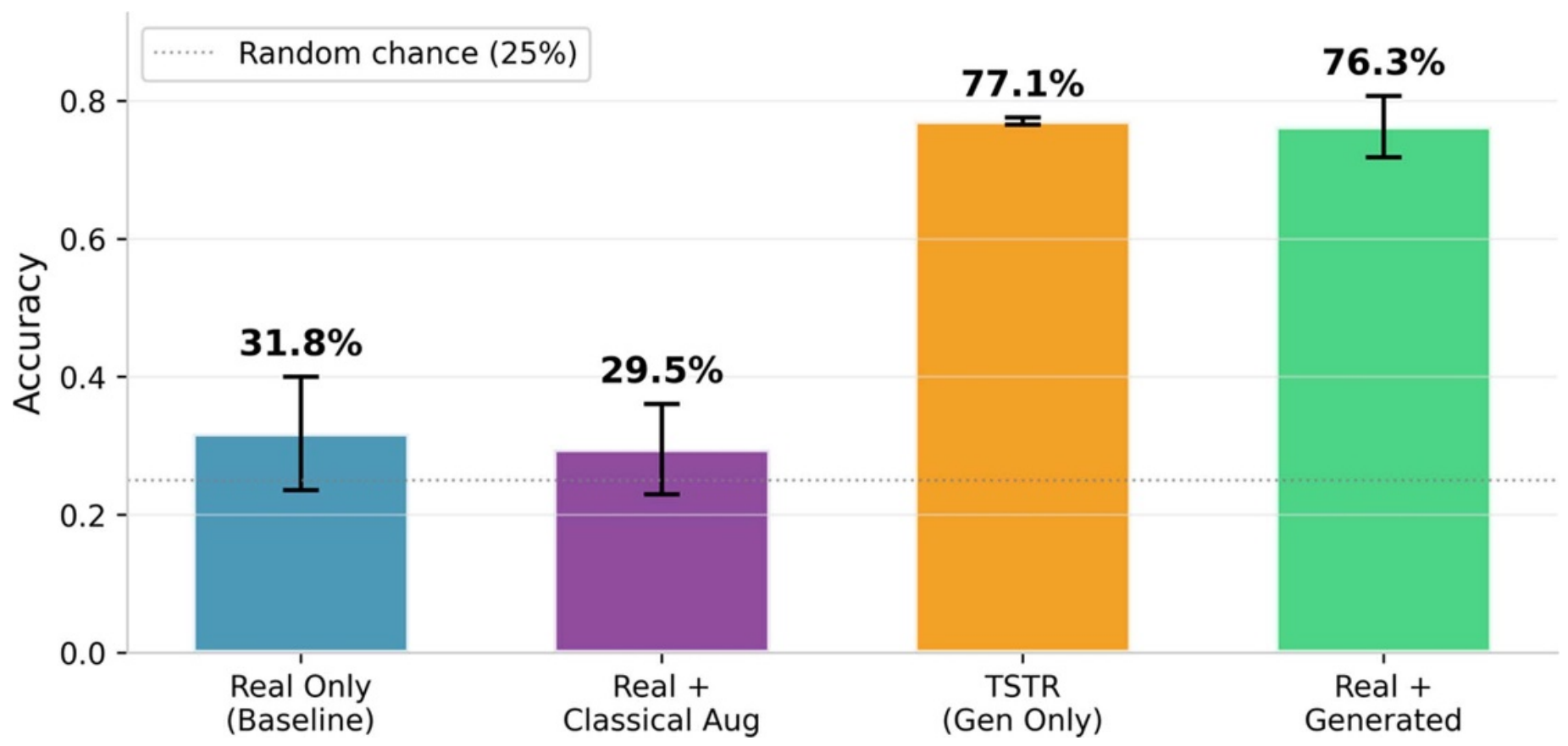

**Figure 8.** Four-class H&Y staging CNN accuracy (Subject level splits, averaged across 10 repeats).

The confusion matrices (figure 9) show pronounced improvements at the most severe stages under synthetic-data training. Most striking is the H&Y 3.0 row under both TSTR and real-plus-synthetic, which concentrates almost entirely on the diagonal with all three off-diagonal entries below 1.6%. Residual confusion under both conditions concentrates between Control and H&Y 2.0 (18.7% Control $\rightarrow$ H&Y 2.0 and 11.0% H&Y 2.0 $\rightarrow$ Control under TSTR; 20.1% and 13.8% respectively under real-plus-synthetic) and between H&Y 2.5 and its adjacent severity classes. This adjacency-structured pattern contrasts with the diffuse confusion observed under the real-only and classic-augmentation conditions, where off-diagonal mass distributes across all severity classes. Under the real-only baseline, for instance, the H&Y 3.0 row distributed 17.6% to Control, 34.0% to H&Y 2.0 and 24.2% to H&Y 2.5, predicting H&Y 2.0 more often than the true class.

Per-class recall (additional plot: figure A.11) shows that every class improved substantially under both synthetic-data conditions. Under TSTR, Control recall rose from 43.5% to 73.0%, H&Y 2.0 from 31.5% to 79.5%, H&Y 2.5 from 17.7% to 71.5% and H&Y 3.0 from 24.2% to 99.9%. The real-plus-synthetic condition produces the same pattern (74.4%, 76.9%, 71.2% and 97.6% respectively). The largest absolute gain in both conditions occurred on H&Y 3.0, the minority class in the real training pool.

Classic augmentation produced mixed per-class effects: Control and H&Y 2.0 recalls fell by 3.9 and 4.8 points respectively, while H&Y 2.5 and H&Y 3.0 rose by 1.1 and 7.4 points. As in the binary task, classic augmentation shifted predictions toward higher-severity classes without improving overall accuracy. H&Y 3.0 received the largest gain but remained at 31.6%, only marginally above chance.

### 4.5. Comparative summary

Figure 10 reports the change in classification accuracy under each non-baseline training condition relative to the real-only baseline. WGAN-GP-generated synthetic data improved classifier accuracy by approximately 20 percentage points on the binary task and 45 percentage points on the four-class task, with TSTR and real-plus-synthetic producing comparable gains under both formulations. Classic time-series augmentation produced no meaningful improvement on either task, slightly reducing accuracy in both cases. The largest per-class gain in both tasks occurred on the minority H&Y 3.0 class, where recall rose from 24.2% under real-only training to 99.9% (TSTR) and 97.6% (real-plus-synthetic).

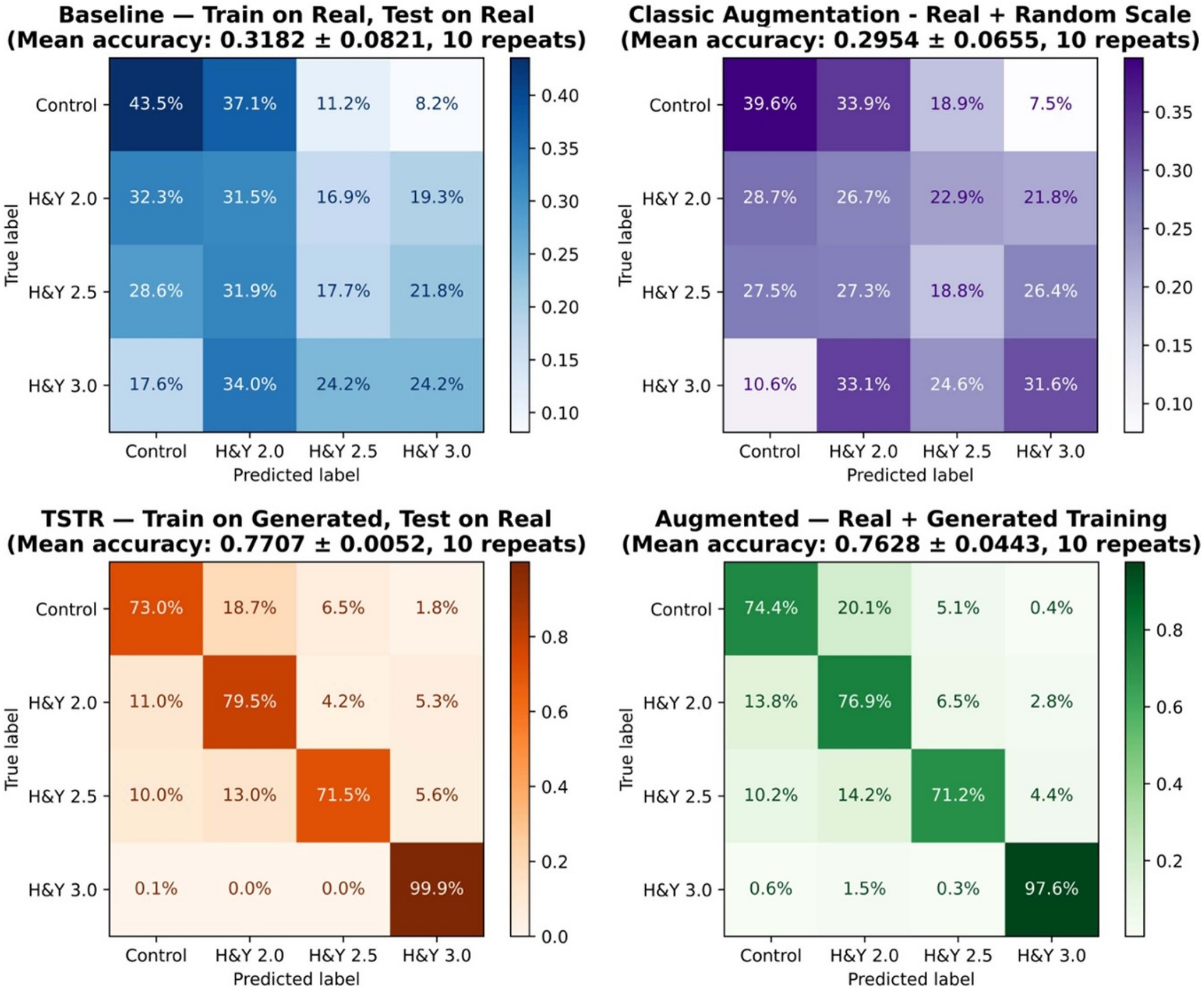

**Figure 9.** Four-class H&Y staging CNN 3-fold CV confusion matrices with training configurations.

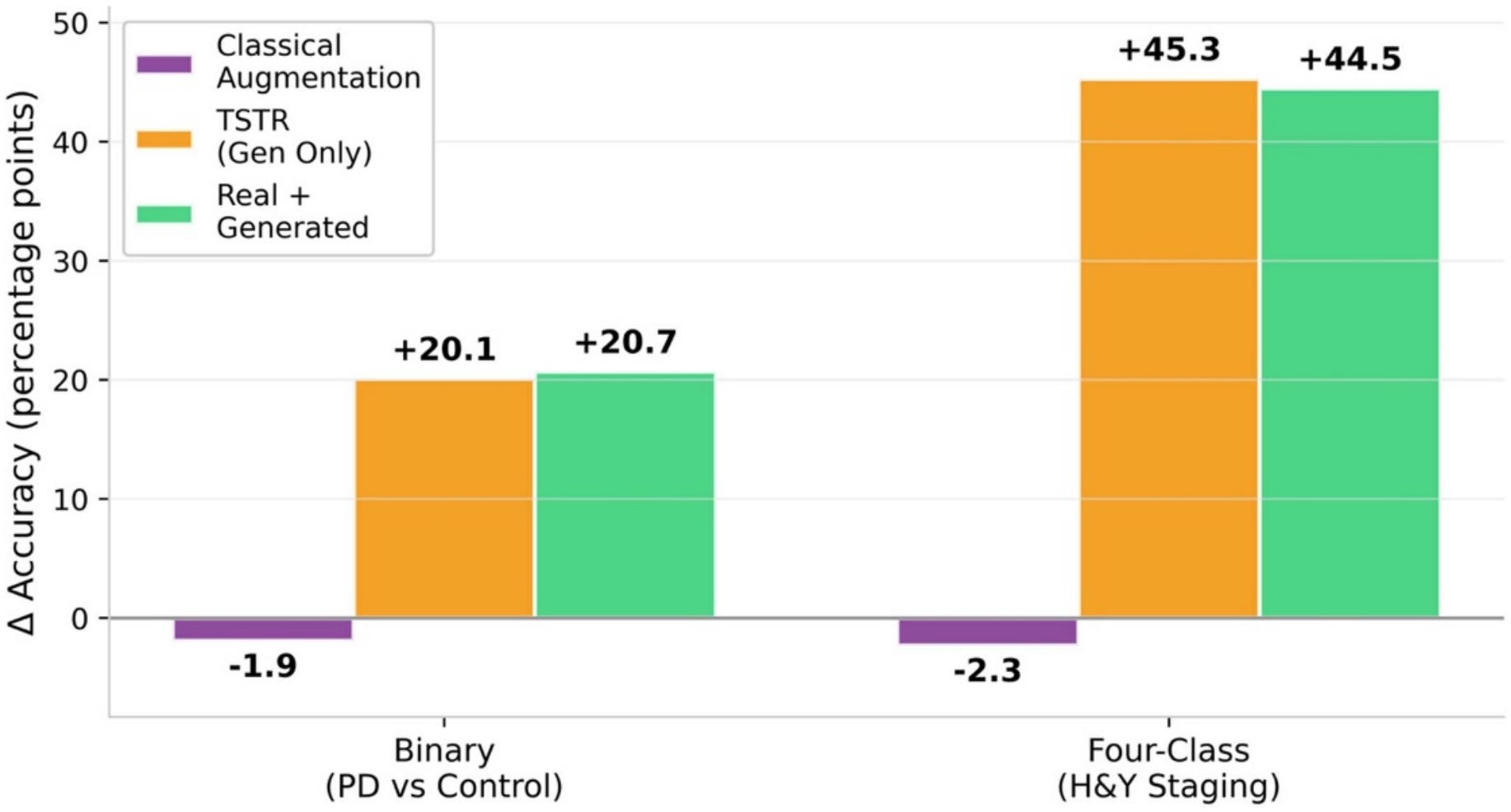

**Figure 10.** Change in accuracy relative to real-only baseline (Refer to absolute-accuracy figures for variability).

## 5. Conclusion and discussion

The results presented in this study demonstrate that a conditional WGAN-GP can generate synthetic VGRF gait signals that substantially improve downstream PD classification. Synthetic-data augmentation raised binary PD detection accuracy from 64.6% to 85.3% (+20.7 percentage points) and four-class H&Y staging accuracy from 31.8% to 76.3% (+44.5 percentage points). The largest single gain occurred on the minority H&Y 3.0 class, where per-class recall rose from 24.2% under real-only training to 97.6% under the real-plus-synthetic condition.

The contrast with classic augmentation is informative. Random time-scaling, the only classic method that did not substantially degrade baseline performance during preliminary testing, still produced no meaningful improvement on either task and slightly reduced accuracy in both binary ($-1.9$ points) and four-class ($-2.3$ points) conditions. The synthetic-data gains therefore appear to reflect not the simple effect of an expanded training set but the cGAN's ability to reproduce class-discriminative VGRF structure that conventional perturbations cannot capture. The TSTR and real-plus-synthetic conditions performed within one percentage point of each other on both tasks, indicating that the synthetic data alone contained the majority of the discriminative information, with the addition of real windows contributing little. Alternative interpretations of these performance gains, including the possibility that classifier performance is constrained primarily by training-set size rather than synthetic-data fidelity, are summarised in table A.13. Several alternative explanations for the observed improvements were considered. Although increasing the effective training-set size is likely to contribute to performance gains, the substantially stronger results obtained using cWGAN-GP augmentation compared with conventional augmentation and SMOTE in figure A.12 suggest that the generated signals contain useful class-discriminative structure beyond simple oversampling. Furthermore, the large improvements observed for the under-represented H&Y 3.0 class indicate that synthetic generation may partially mitigate the effects of class imbalance while preserving clinically meaningful gait characteristics. Furthermore, the substantially lower variance reported for TSTR (0.6% vs 5.3%) reflects the absence of cross-fold real-data variation in this condition rather than improved stability.

Reported improvements from GAN-based augmentation in comparable medical-signal studies typically fall in the 5–10 percentage-point range: 7.1 points on liver lesion sensitivity [30], an average 7% accuracy gain across thirty ECG studies [34] and 6.45 points on combined EEG/ECG classification [35]. The 20 to 45 point gains reported here exceed these by a substantial margin.

The effect of data scarcity on generative performance was investigated by training the WGAN-GP using approximately one-third, two-thirds and the full available subject pool (figures A.13 and A.14). Although downstream classification performance increased with additional training subjects, generators trained on substantially reduced datasets continued to outperform the real-only baseline, indicating that the proposed approach remains effective under realistic low-data conditions.

The synthetic-quality evaluation offers partial insight into the source of these gains. The M-shape ratio, the strongest single discriminator on real data (Spearman $\rho = -0.28$), was the only feature with full trend preservation and the highest cross-class distributional fidelity, plausibly accounting for much of the classifier's success at distinguishing severity stages. The apparent failure of stride and swing variability features to track severity on synthetic data was contradicted by the autocorrelation analysis, which showed appropriate stride-to-stride irregularity at the signal level, suggesting the divergence reflects limitations in estimating coefficients of variation from short ($\sim$12 s) windows rather than a generative failure.

More notably, H&Y 3.0 showed the least effective feature-level distributional fidelity, yet achieved the highest classifier recall under both synthetic-data conditions. Two interpretations are consistent with this: the cGAN encodes class-discriminative information not captured by the present feature set, and the classifier exploits GAN-specific artefacts rather than clinical structure. Distinguishing these, either through feature-importance analysis on held-out real data or adversarial probing of the classifier, bears directly on whether the augmentation gains reflect clinical signal or a generative side-channel.

## Data availability statements

Gait in Parkinson's Disease by Jeffrey Hausdorff: https://physionet.org/content/gaitpdb/1.0.0/.

Additional project statistical analysis: https://github.com/tomgosney/SyntheticDataGenerationtoImproveParkinsonsDiseaseSeverityClassification.

The data that support the findings of this study are openly available at the following URL/DOI: https://github.com/tomgosney/SyntheticDataGenerationtoImproveParkinsonsDiseaseSeverityClassification.

## Code availability

Code used to create, train and tests the WGAN-GP and CNNs: https://github.com/tomgosney/SyntheticDataGenerationtoImproveParkinsonsDiseaseSeverityClassification.

## Funding

The authors gratefully acknowledge the University of Bath for supporting the publication fee associated with this work. The authors received no external funding for the research, development, or authorship of this work.

## Ethics declarations

Data in the PhysioNet Gait in Parkinson’s database was collected under the original study’s ethical approvals and is publicly available in de-identified form.

## Author contributions

Thomas Gosney 0009-0000-3749-2318
Conceptualization (equal), Data curation (lead), Formal analysis (lead), Investigation (lead), Methodology (equal), Software (lead), Validation (lead), Visualization (lead), Writing – original draft (lead)

Marios Impraimakis 0000-0001-9350-2680
Conceptualization (equal), Methodology (equal), Writing – review & editing (lead)

## Appendix

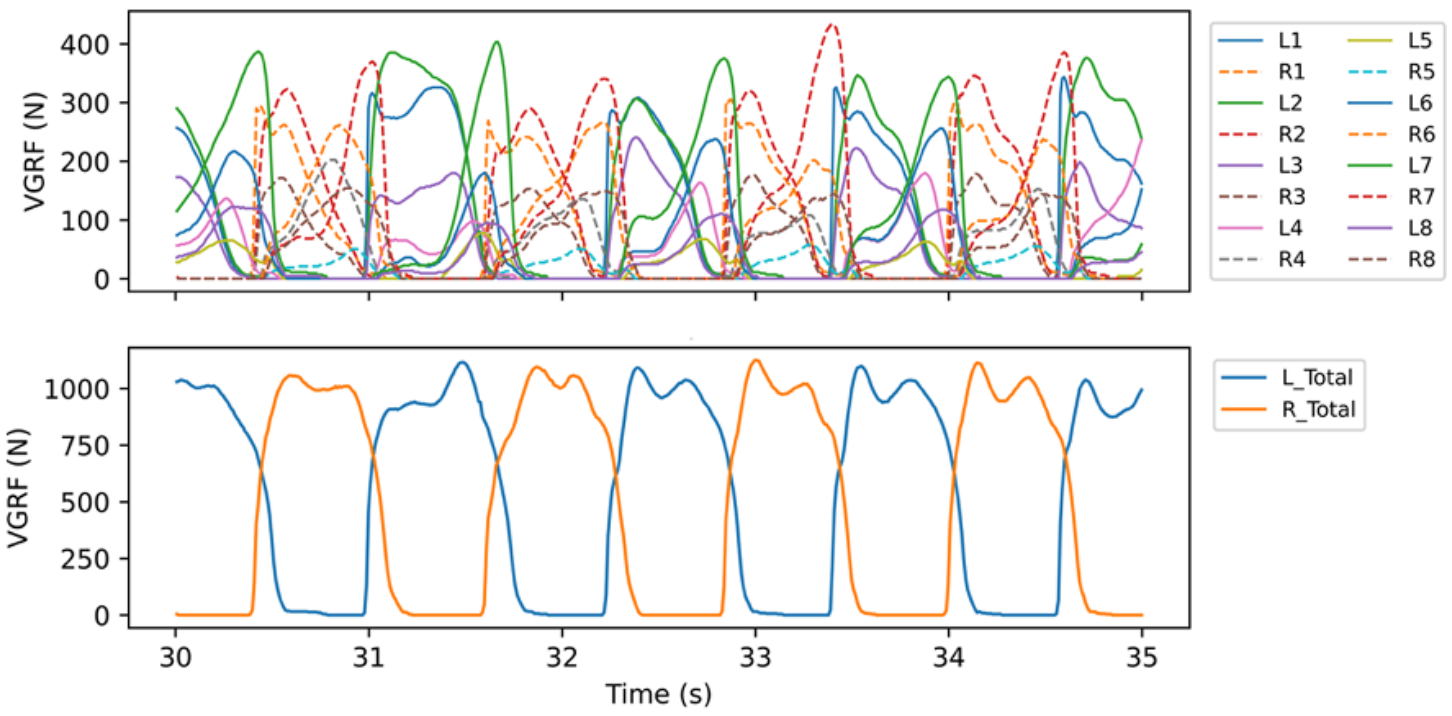

**Figure A.1.** Sixteen vs two channel waveform comparison.

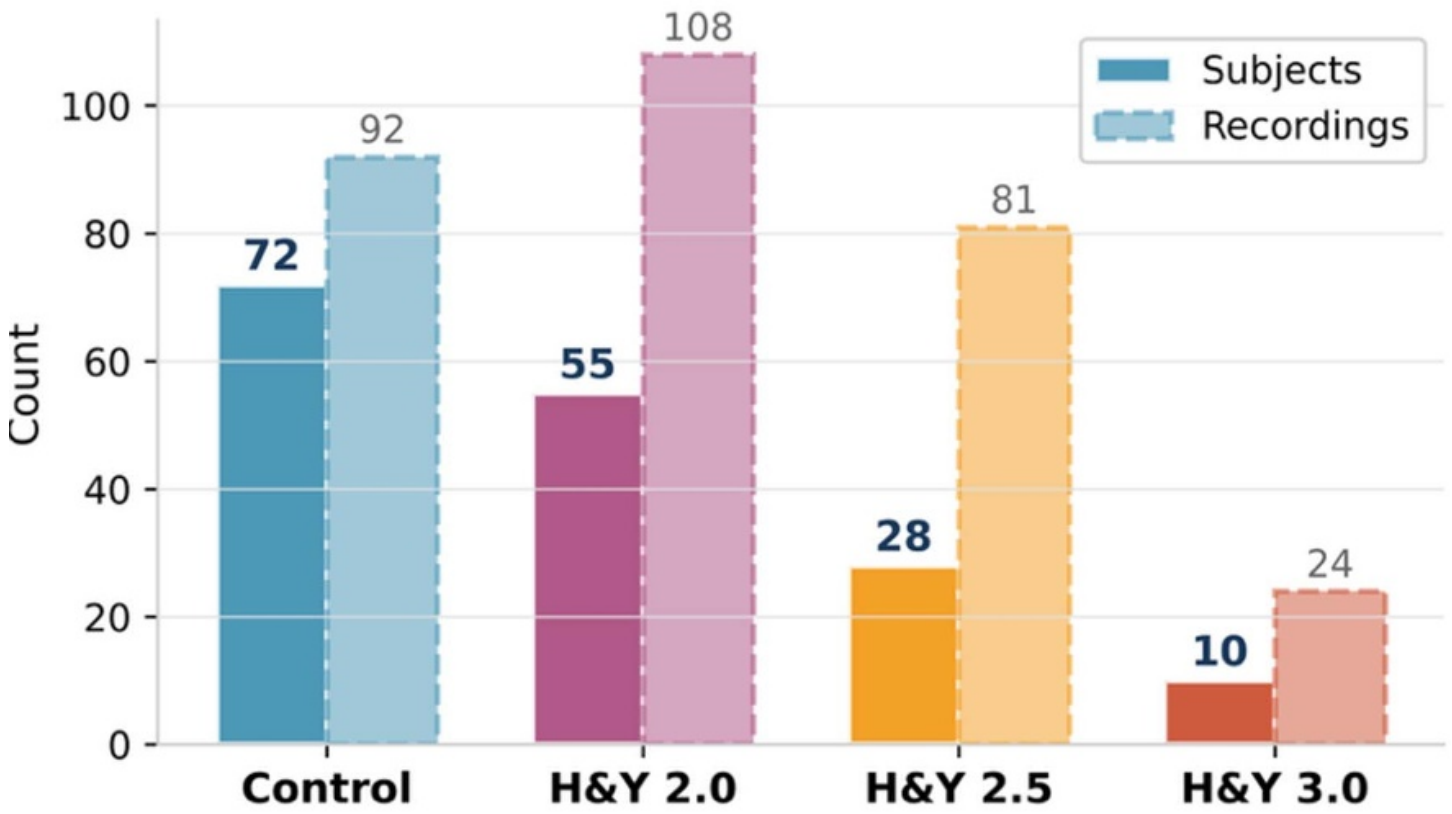

**Figure A.2.** Subjects and recordings per h&y stage in Physionet Gait.

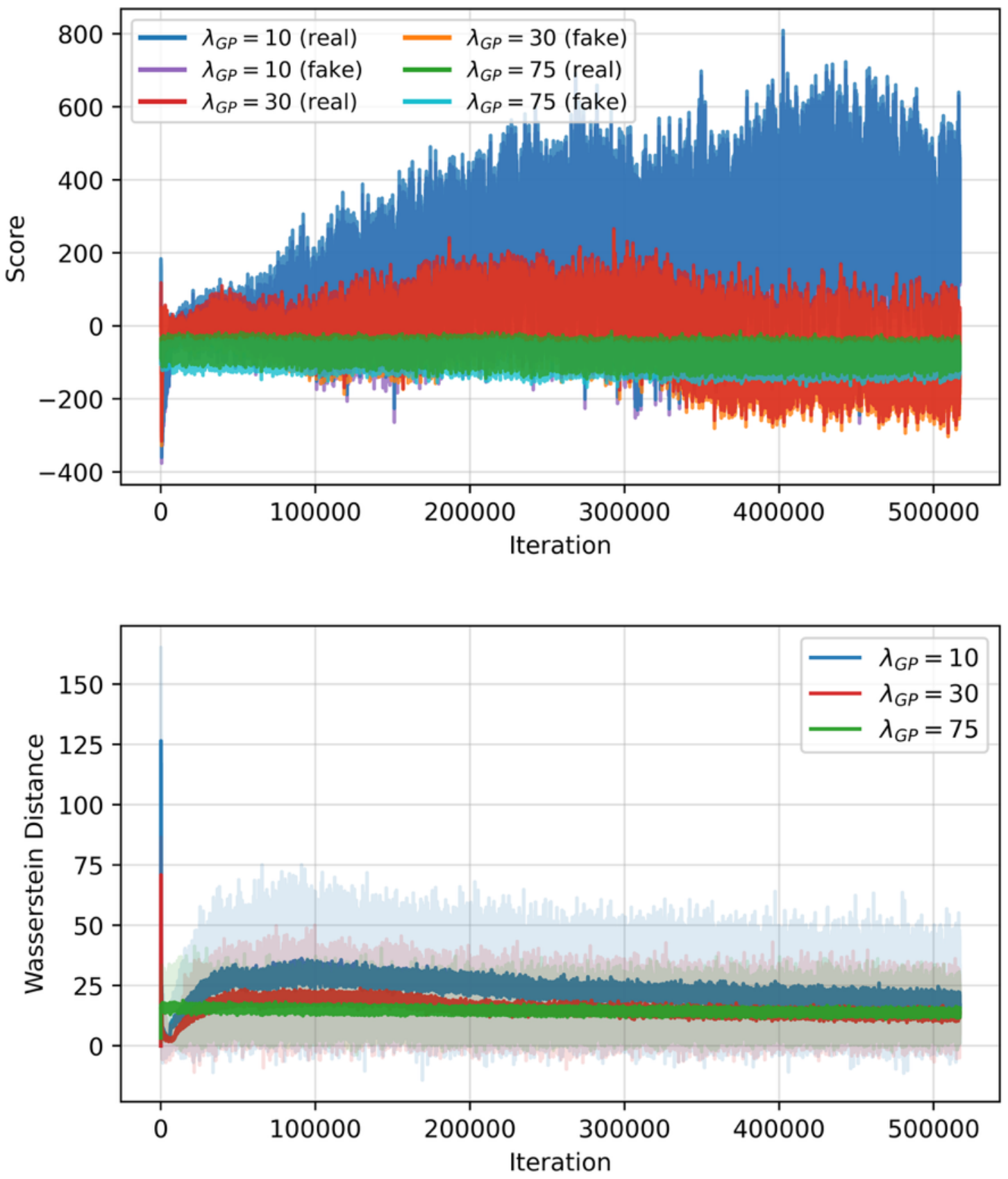

**Figure A.3.** WGAN-GP training performance with varying gradient penalties.

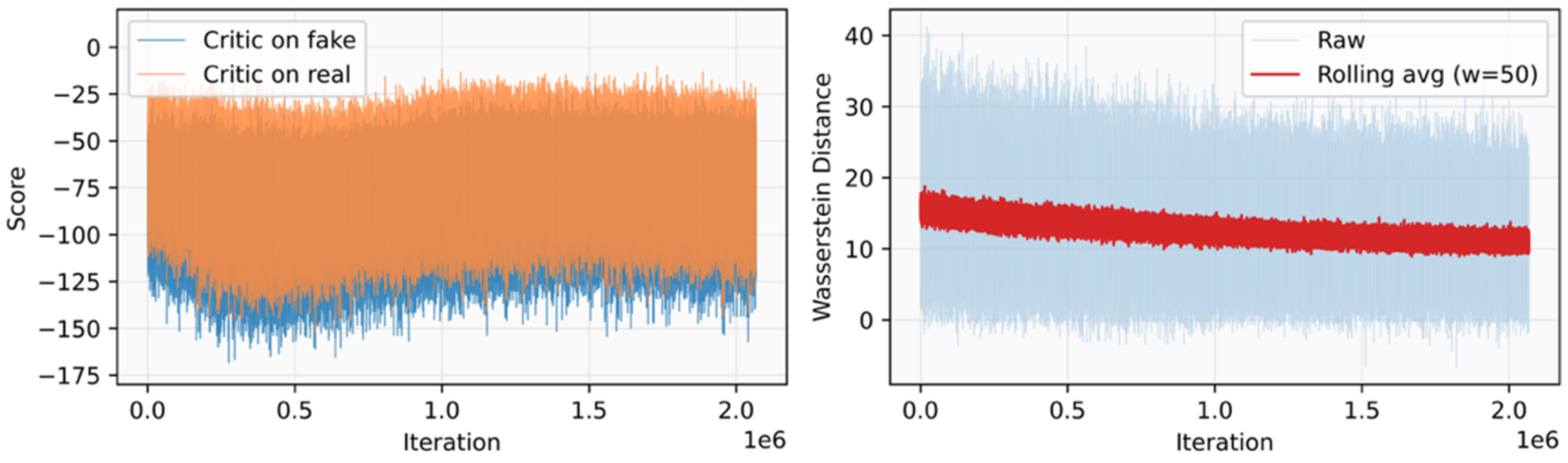

**Figure A.4.** Training performance—final wgan-gp training to 5000 Epochs.

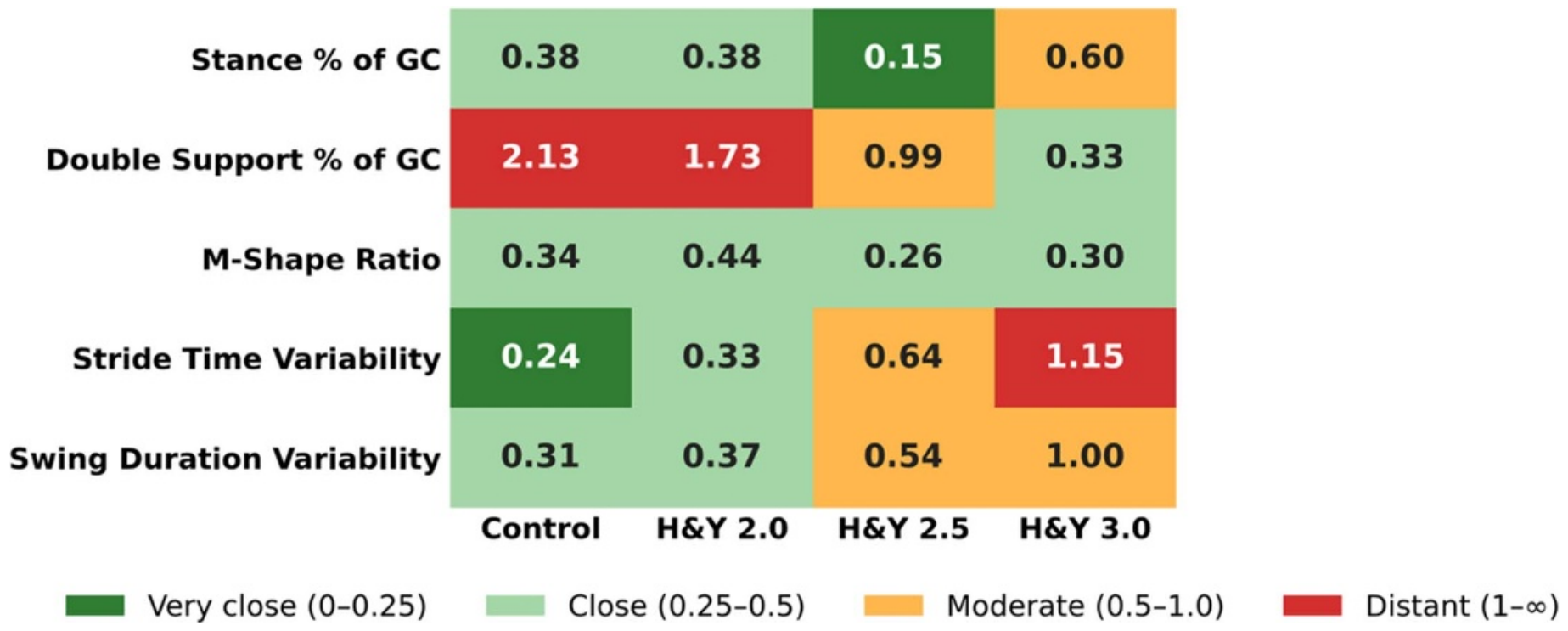

| | Control | H&Y 2.0 | H&Y 2.5 | H&Y 3.0 |
|---|---|---|---|---|
| **Stance % of GC** | 0.38 | 0.38 | 0.15 | 0.60 |
| **Double Support % of GC** | 2.13 | 1.73 | 0.99 | 0.33 |
| **M-Shape Ratio** | 0.34 | 0.44 | 0.26 | 0.30 |
| **Stride Time Variability** | 0.24 | 0.33 | 0.64 | 1.15 |
| **Swing Duration Variability** | 0.31 | 0.37 | 0.54 | 1.00 |

**Figure A.5.** Normalised Wasserstein distance between synthetically generated data's H&Y stagings.

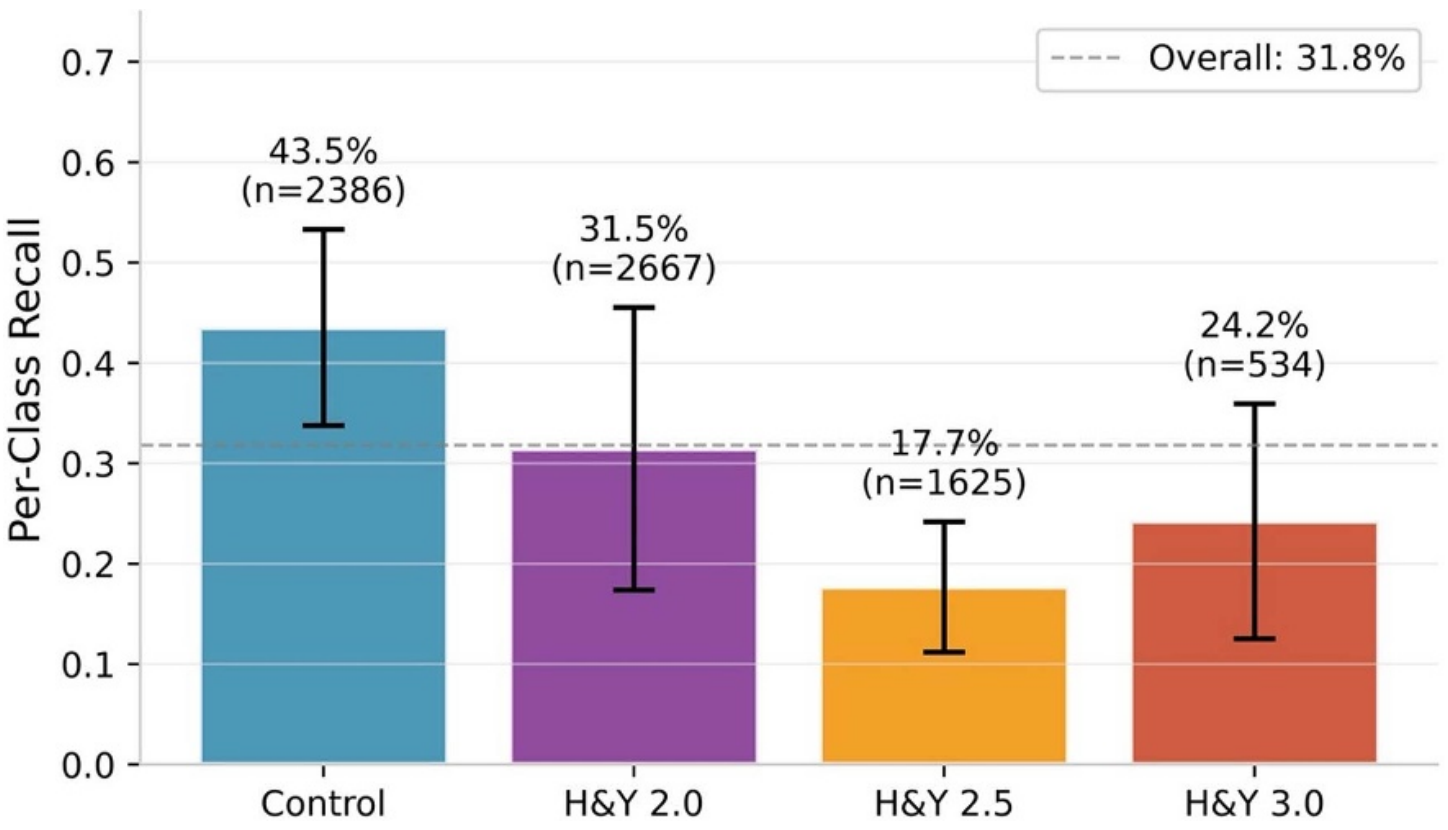

**Figure A.6.** Per-class recall—PD severity CNN 3-Fold CV (10 repeats).

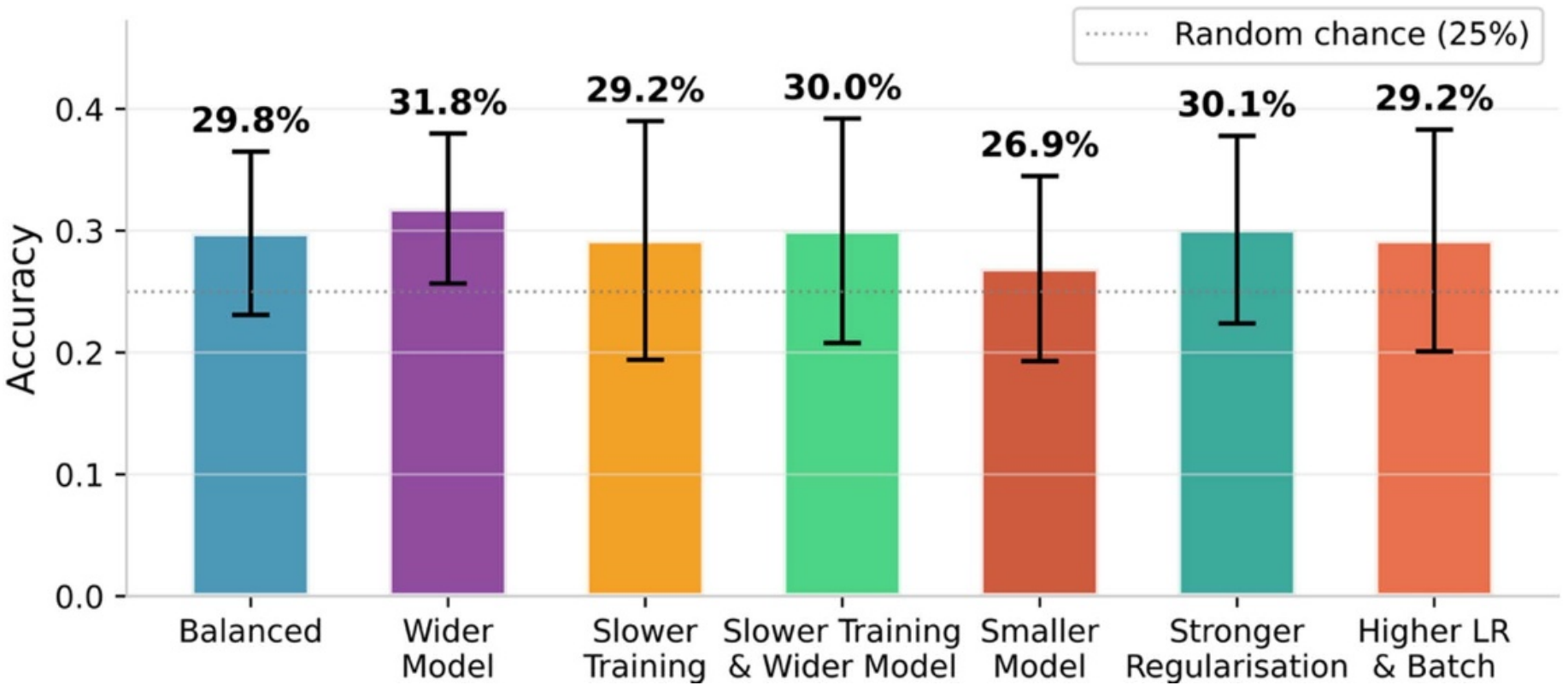

**Figure A.7.** CNN hyperparameter accuracy performance Comparison.

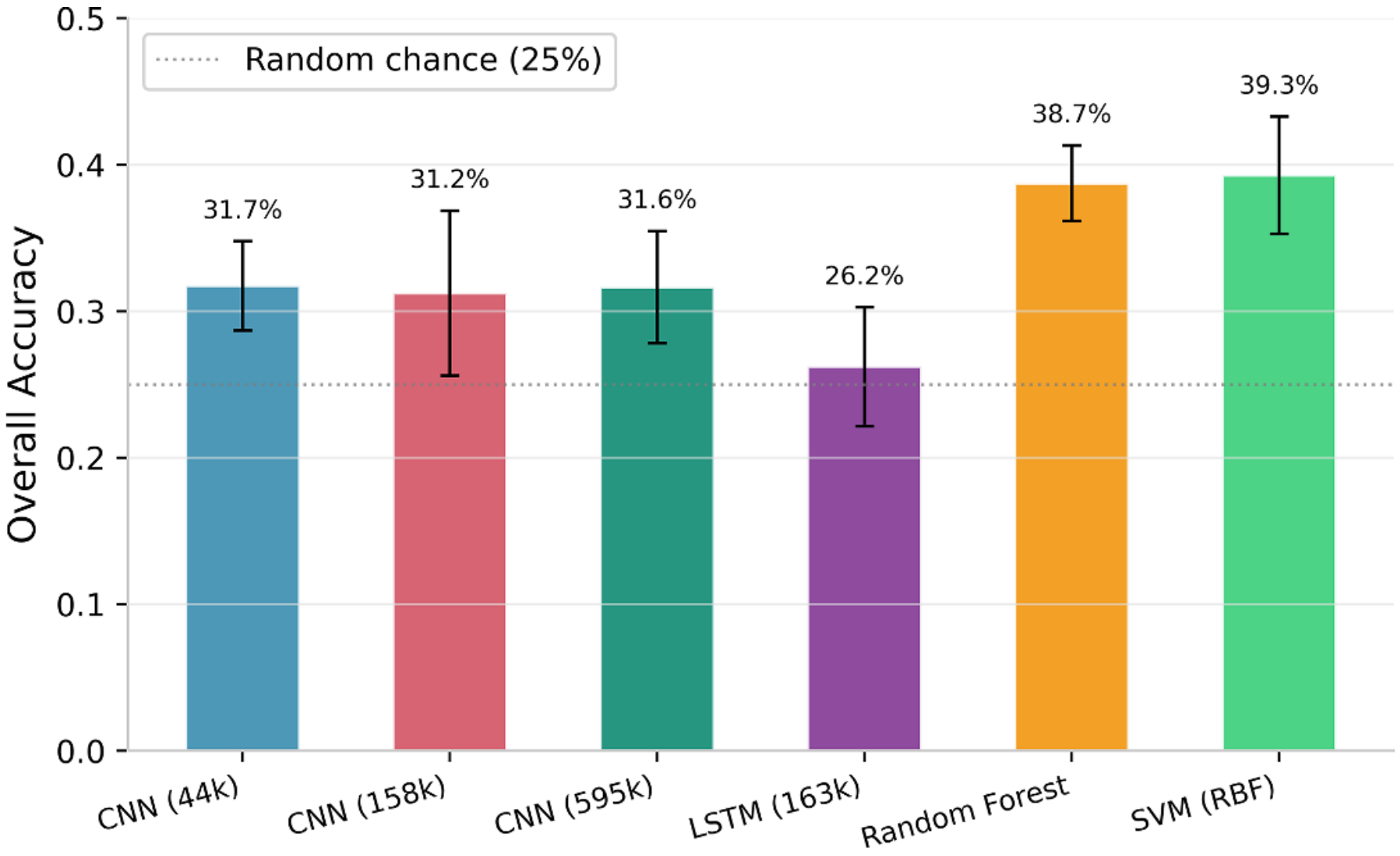

**Figure A.8.** Four-class H&Y staging accuracy for alternative classifiers trained on real data only.

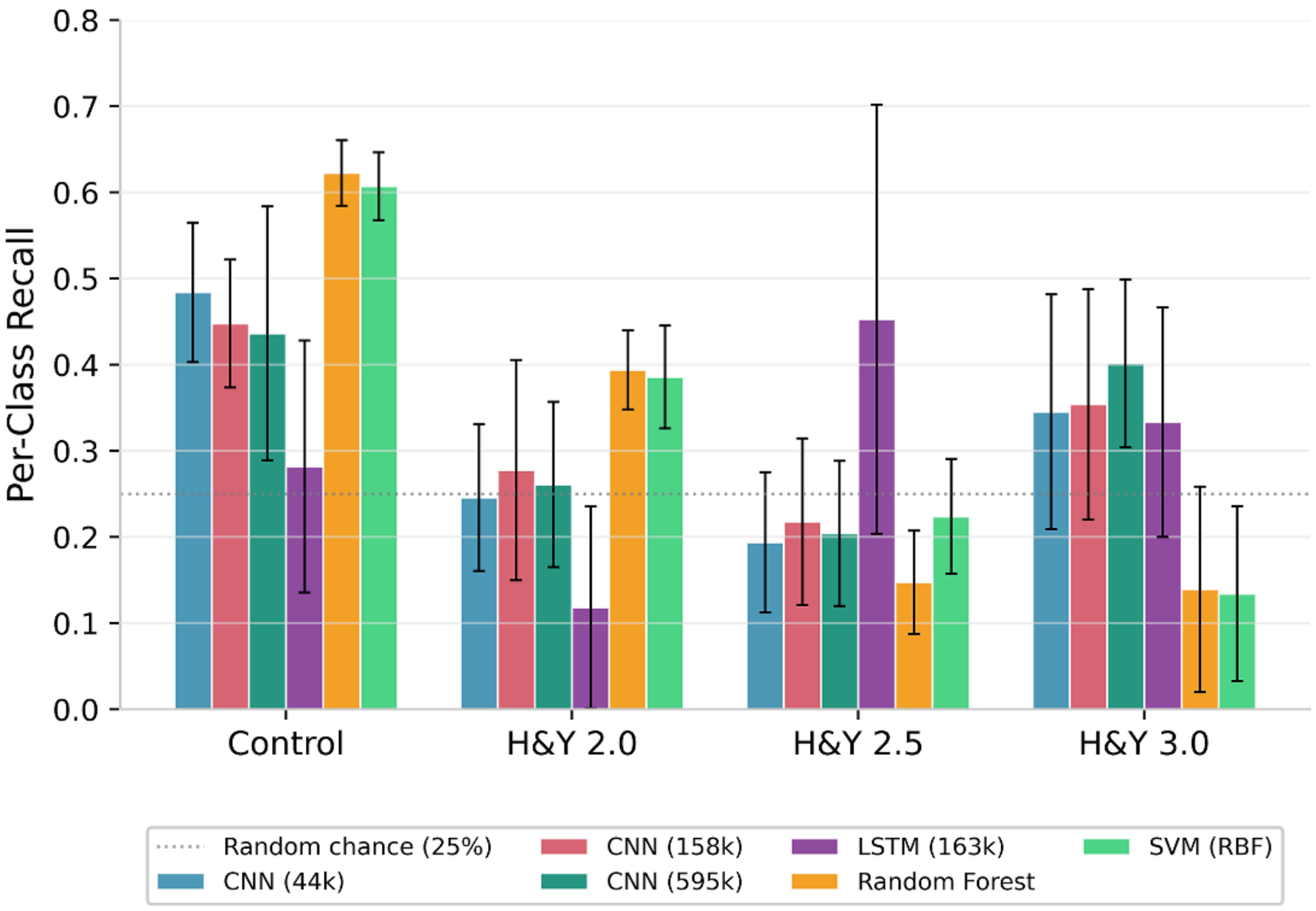

**Figure A.9.** Per-class recall for the same six classifiers under the identical protocol.

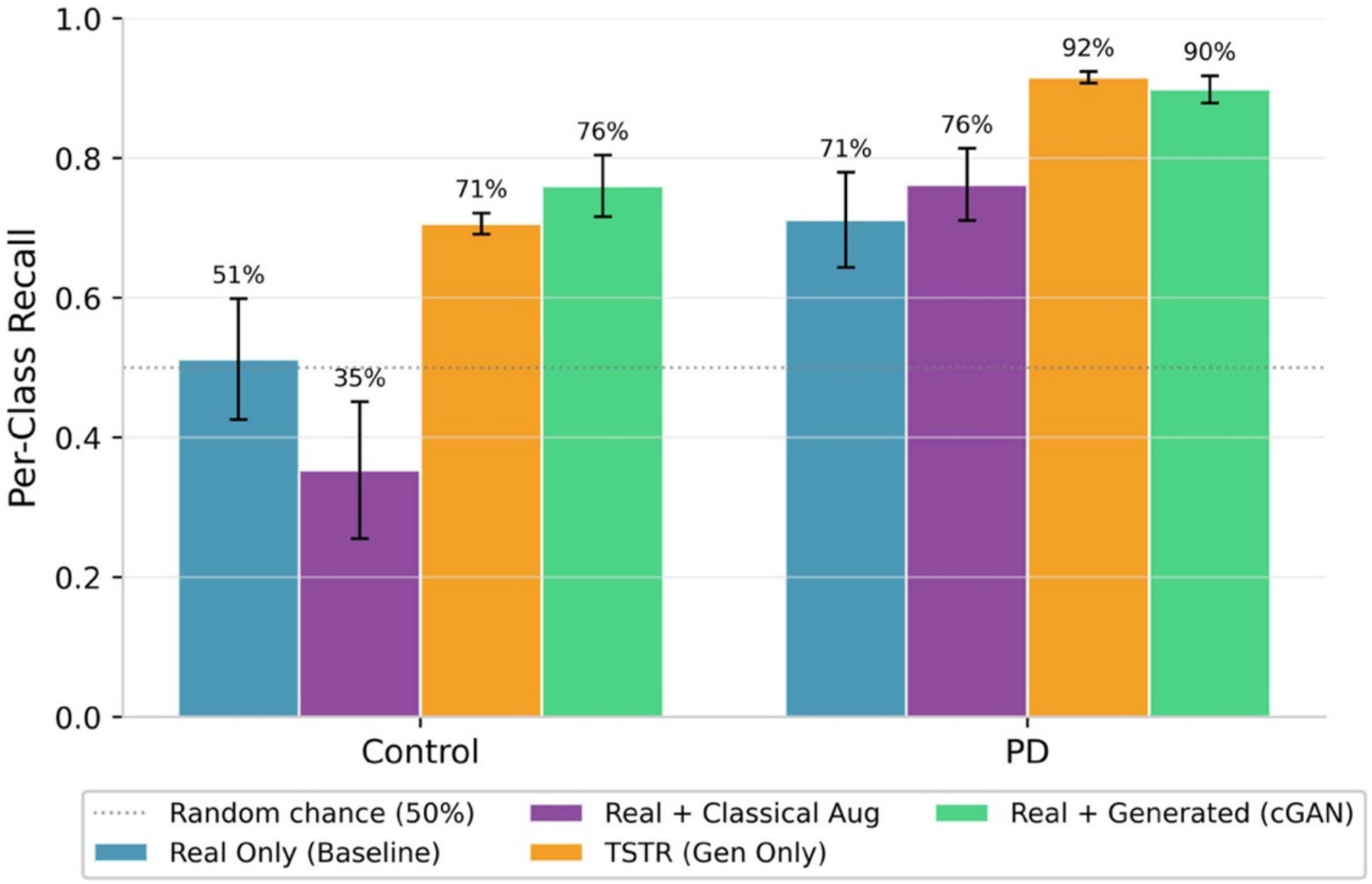

**Figure A.10.** Per-class recall—binary PD detection CNN 3-Fold CV.

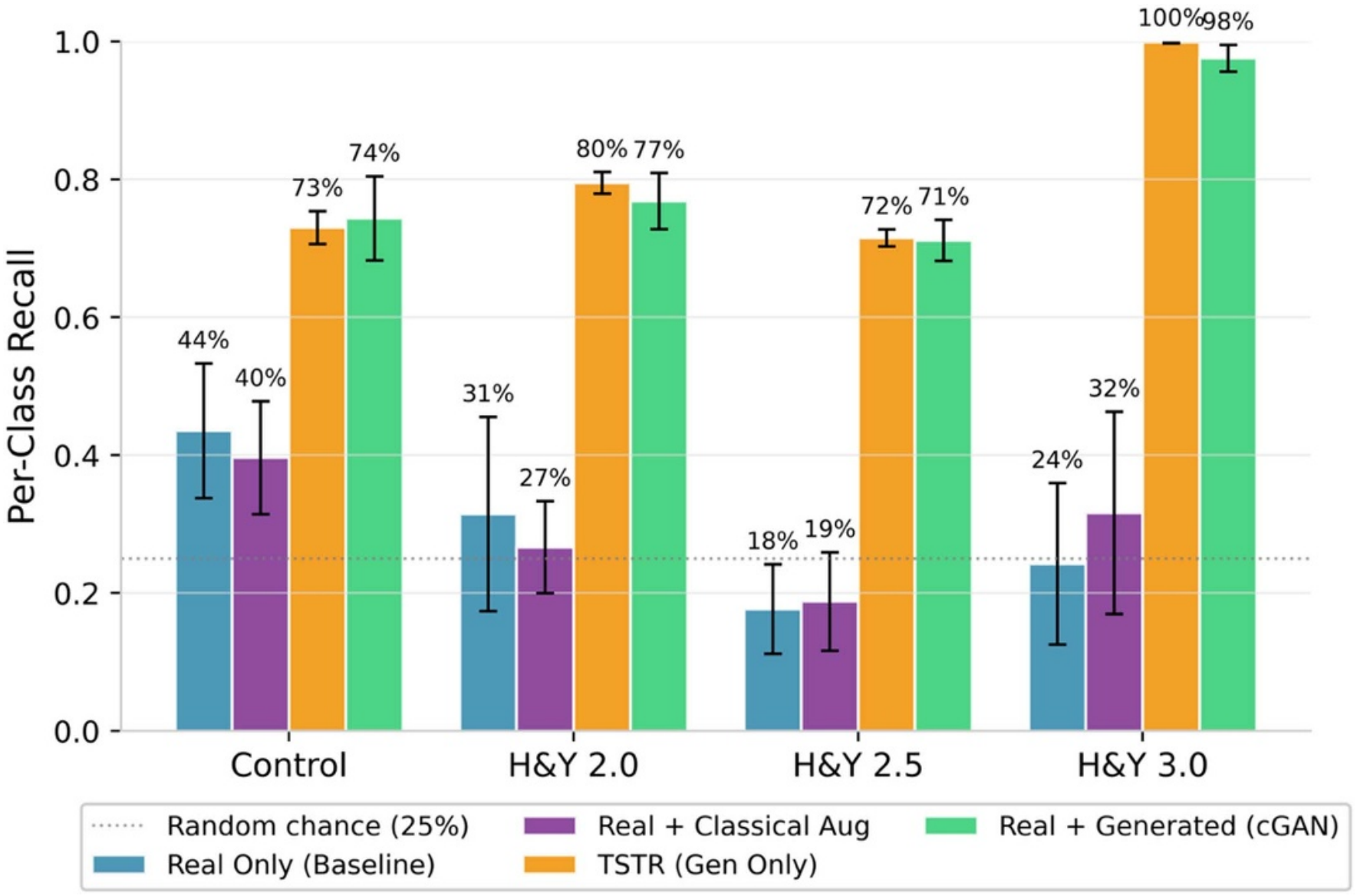

**Figure A.11.** Per-class recall - 4-class H&Y staging CNN 3-Fold CV.

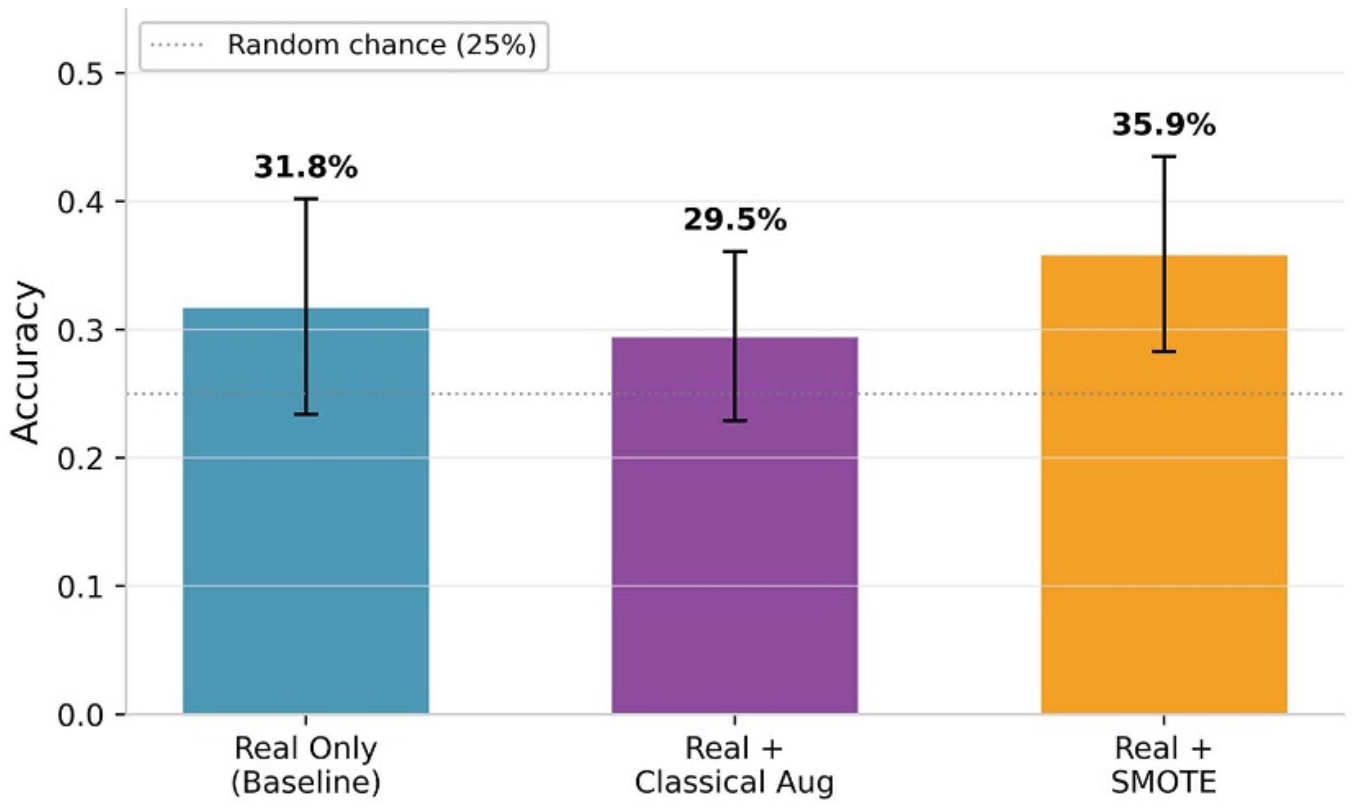

**Figure A.12.** Four-class accuracy for the real-only baseline, classical time-series augmentation and SMOTE oversampling.

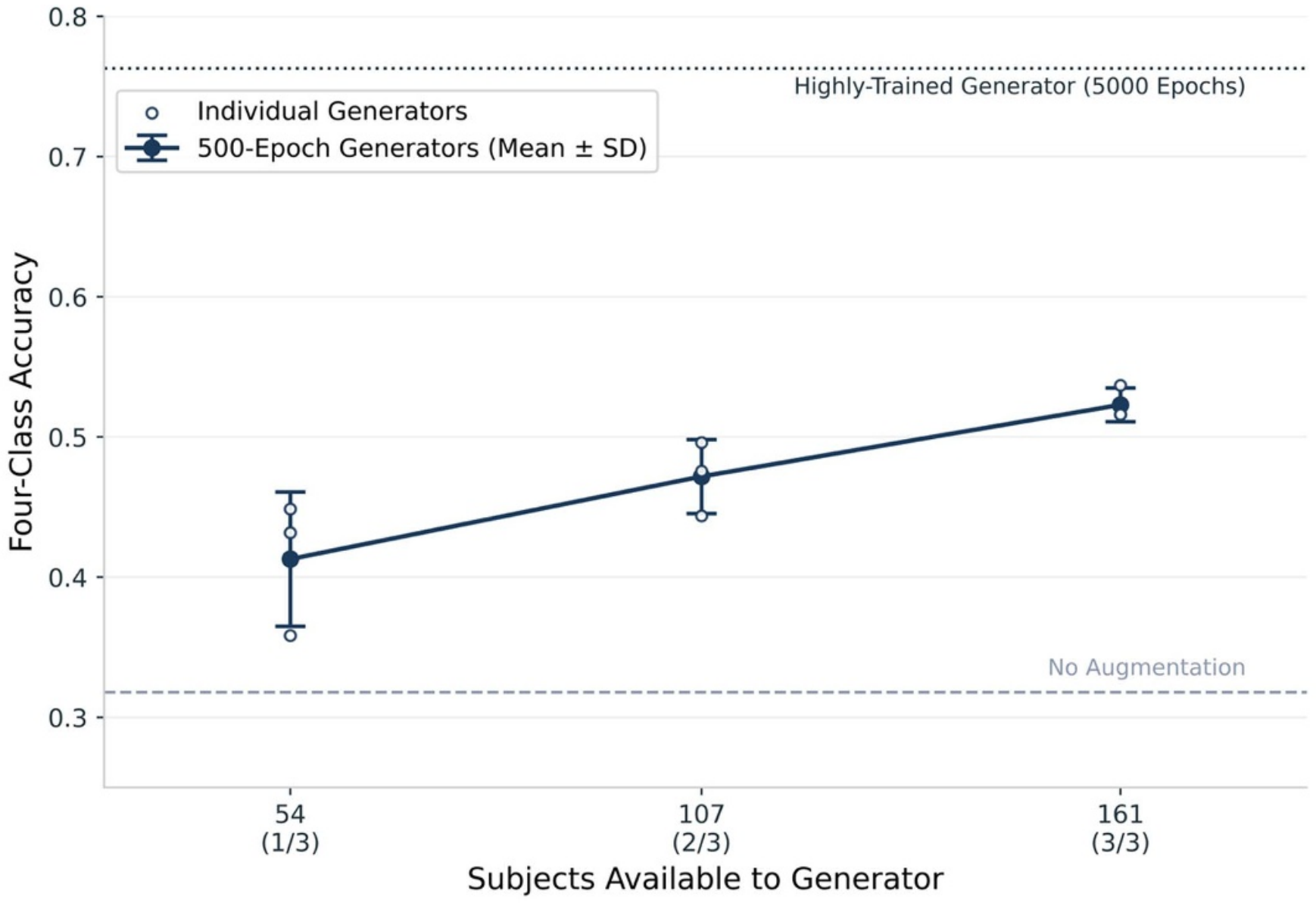

**Figure A.13.** Downstream four-class accuracy against the number of subjects available for cWGAN-GP training.

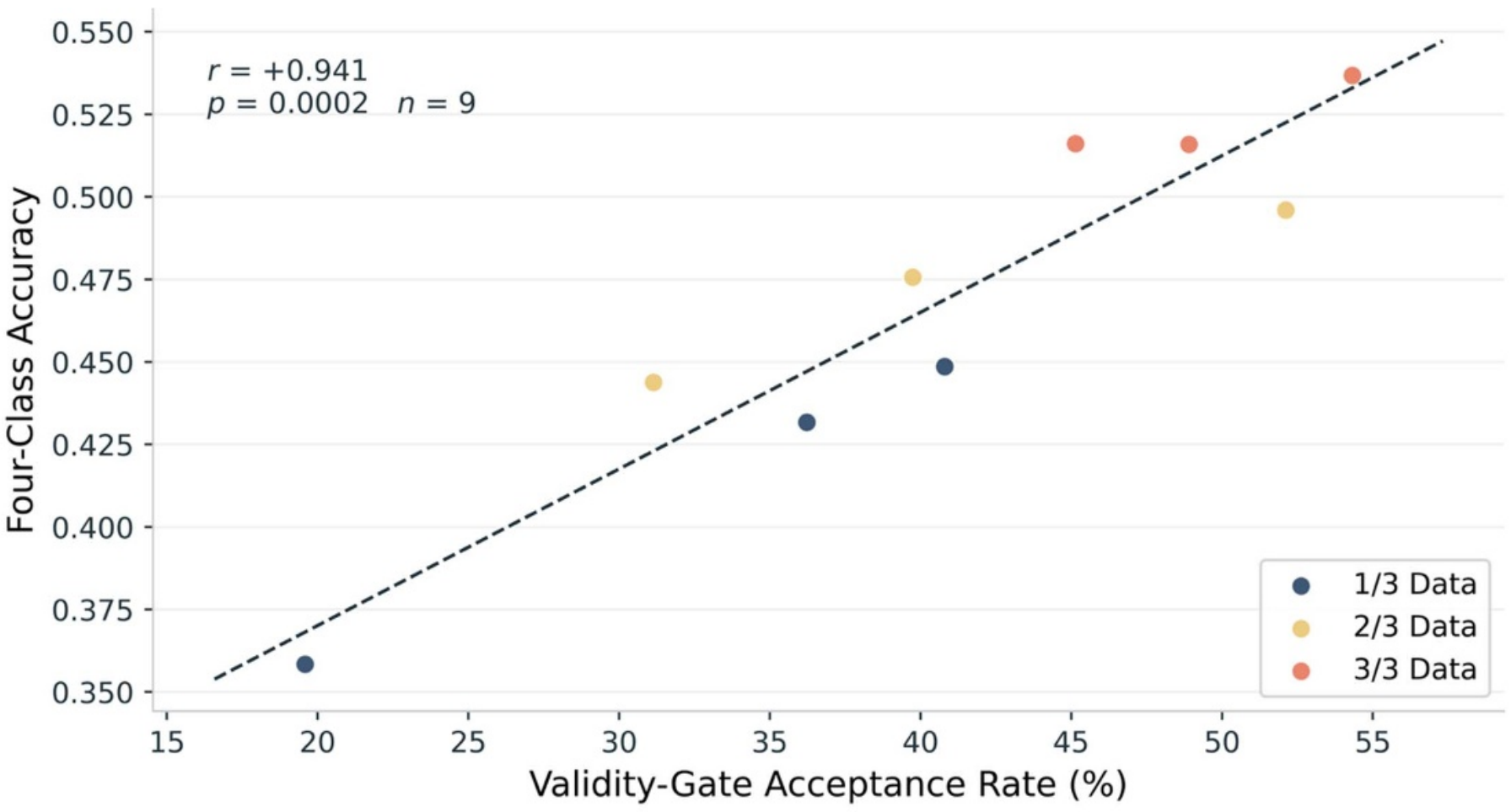

**Figure A.14.** Validity-gate acceptance rate against downstream four-class accuracy.

**Table A.1.** Limitations of Existing PD Gait-Analysis Approaches and Contributions of the Proposed Method.

| Limitation | Impact | Proposed Solution |
| --- | --- | --- |
| Limited labelled gait data [10, 11] | Small datasets | Synthetic VGRF generation |
| Class imbalance [58] | Poor minority recall | Conditional synthesis |
| Conventional augmentation [27, 52] | Low realism | Distribution learning |
| Few VGRF generative studies [45, 48] | Limited evidence | Severity-stage evaluation |
| Synthetic-data fidelity concerns [28, 29] | Reduced trust | Multi-level validation |

**Table A.2.** H&Y Severity Stages and Definitions [63].

| Stage | Subjects in Study | Symptoms |
| --- | --- | --- |
| ()0 | 72 | Healthy |
| 1.0 | 0 | Unilateral involvement only |
| 1.5 | 0 | Unilateral and axial involvement |
| 2.0 | 55 | Bilateral involvement without impairment of balance |
| 2.5 | 28 | Mild bilateral involvement with recovery on retropulsion(pull) test |
| 3.0 | 10 | Mild to moderate bilateral involvement, some posturalinstability but physically independent |
| 4.0 | 0 | Severe disability, still able to walk and to standunassisted |
| 5.0 | 0 | Wheelchair bound or bedridden unless aided |

**Table A.3.** Windows Removed by Pre-Generation Filtering Prior to WGAN-GP Training.

| Class | Total Windows | Windows Kept | % Kept |
| --- | --- | --- | --- |
| Control | 2592 | 2386 | 92.1 |
| H&Y 2.0 | 2954 | 2667 | 90.3 |
| H&Y 2.5 | 1919 | 1625 | 84.7 |
| H&Y 3.0 | 633 | 534 | 84.4 |

**Table A.4.** Features of gait extracted from the real PhysioNet Dataset to test for correlation with Parkinson’s Disease.

| Category | Features |
| --- | --- |
| Temporal | Swing DurationStance as % Gait CycleCadenceDouble Support Time % G ait Cycle |
| General Force Features | M-shape to Non-M-shape ratioPeak Force as % Body WeightTime to Peak ForceTime to Peak Force as % Gait CycleLoading Rate Normalised to Body WeightUnloading Rate Normalised to Body WeightTotal Impulse Normalised to Body Weight |
| M-shape Features | F1% Body WeightF2% Body WeightF Valley% Body WeightF1 / F2 RatioTime to F1% Gait CycleTime to F2% Gait CycleF1/Valley% Body WeightF2/Valley% Body WeightMidstance Rate Normalised to Body WeightLoading Impulse Normalised to Body WeightPush Off Impulse Normalised to Body WeightLoading/Push Off Ratio |
| Variability | Stride Time Coefficient of VariationSwing Duration Coefficient of VariationF1 Coefficient of VariationF2 Coefficient of VariationPeak Force Variation |
| Asymmetry | Stance Time AsymmetrySwing Time AsymmetryPeak Force Time Asymmetry |
| Frequency | Dominant FrequencyHarmonic RatioStride Band PowerStride Power RatioSpectral Entropy |

**Table A.5.** WGAN-GP Generator Network Layers.

| Layer | In Channels | Out Channels | Kernel | Stride | Pad | Output Length | Activation |
| --- | --- | --- | --- | --- | --- | --- | --- |
| ()1 | 1025 | 512 | 5 | 1 | 0 | 8 | BN $\rightarrow$ ReLU |
| 2 | 512 | 256 | 10 | 4 | 1 | 36 | BN $\rightarrow$ ReLU |
| 3 | 256 | 128 | 12 | 4 | 1 | 150 | BN $\rightarrow$ ReLU |
| 4 | 128 | 64 | 5 | 4 | 1 | 599 | BN $\rightarrow$ ReLU |
| 5 | 64 | 2 | 7 | 2 | 1 | 1201 | None |

**Table A.6.** WGAN-GP Critic Network Layers.

| Layer | In Channels | Out Channels | Kernel | Stride | Pad | Output Length | Activation |
| --- | --- | --- | --- | --- | --- | --- | --- |
| 1 | 3 | 512 | 17 | 2 | 1 | 594 | LeakyReLU (0.2) |
| 2 | 512 | 256 | 16 | 4 | 1 | 146 | LeakyReLU (0.2) |
| 3 | 256 | 128 | 16 | 4 | 1 | 34 | LeakyReLU (0.2) |
| 4 | 128 | 64 | 8 | 4 | 1 | 8 | LeakyReLU (0.2) |
| 5 | 64 | 1 | 8 | 1 | 0 | 1 | None |

**Table A.7.** Final WGAN-GP Hyperparameters for Training.

| Hyperparameter | Value |
| --- | --- |
| Latent dimension ($z$) | 100 |
| Class embedding dimension | 100 |
| Base filter count | 64 |
| Batch size | 16 |
| Learning rate | 0.0001 |
| Optimiser | Adam ($\beta_1 = 0.0$, $\beta_2 = 0.9$) |
| Critic-to-generator update ratio (*n*_critic) | 3 |
| Gradient penalty coefficient ($\lambda$) | 75 |
| Weight initialisation | Xavier uniform, zero biases |
| BatchNorm $\epsilon$ (Generator only) | $5 \times 0.00001$ |
| Total training epochs | 5000 |

**Table A.8.** Spearman Correlation Coefficient Comparison of Gait Features and H&Y Severity Between Real and Generated Signals.

| Feature | Category | $\rho$ (real) | $\rho$ (synth) | Trend preserved? |
| --- | --- | --- | --- | --- |
| M-shape ratio | Force | −0.28 | −0.35 | Yes |
| Stance % of Gait Cycle | Temporal | +0.29 | −0.08 | No |
| Double Support % of Gait Cycle | Temporal | +0.36 | −0.14 | No |
| Stride Time Variability | Variability | +0.29 | −0.02 | No |
| Swing Duration Variability | Variability | +0.27 | −0.17 | No |

**Table A.9.** Architecture of CNN used for either PD Identification vs Control (classes = 2) or PD severity (classes = 4).

| Layer | In Channels | Out Channels | Kernel | Stride | Pad | Output Length | Activation |
|---|---|---|---|---|---|---|---|
| Conv1 | 2 | 64 | 7 | 1 | 3 | 1201 | BN → ReLU |
| MaxPool1 | 64 | 64 | 4 | 4 | 0 | 300 | None |
| Conv2 | 64 | 128 | 5 | 1 | 2 | 300 | BN → ReLU |
| MaxPool2 | 128 | 128 | 4 | 4 | 0 | 75 | None |
| Conv3 | 128 | 256 | 3 | 1 | 1 | 75 | BN → ReLU |
| GAP | 256 | 256 | — | — | — | 1 | None |
| FC1 | 256 | 64 | — | — | — | — | Dropout(0.2) → ReLU |
| FC2 | 64 | *classes* (2 or 4) | — | — | — | — | Dropout(0.2) → (logits) |

**Table A.10.** PD Severity (Control, H&Y 2.0, H&Y 2.5, H&Y 3.0) CNN Classification Performance with Varying Hyperparameter Configurations.

| Configuration | Base Filters | Batch Size | Dropout | Learning Rate | Weight Decay | Patience | Accuracy |
|---|---|---|---|---|---|---|---|
| Balanced | 32 | 64 | 0.4 | $3 \times 10^{-4}$ | $1 \times 10^{-3}$ | 25 | 29.8% ± 6.7% |
| Wider model | 64 | 64 | 0.2 | $3 \times 10^{-4}$ | $5 \times 10^{-4}$ | 25 | 31.82% ± 6.16 |
| Slower training | 32 | 32 | 0.3 | $1 \times 10^{-4}$ | $1 \times 10^{-4}$ | 25 | 29.2% ± 9.8% |
| Slower training & wider model | 64 | 64 | 0.3 | $1 \times 10^{-4}$ | $1 \times 10^{-4}$ | 25 | 30.0% ± 9.2% |
| Smaller model | 16 | 64 | 0.4 | $1 \times 10^{-3}$ | $1 \times 10^{-4}$ | 25 | 26.9%± 7.6% |
| Stronger regularisation | 32 | 64 | 0.5 | $1 \times 10^{-3}$ | $1 \times 10^{-3}$ | 25 | 30.1% ±7.7% |
| Higher learning rate and batch | 32 | 128 | 0.3 | $3 \times 10^{-3}$ | $1 \times 10^{-4}$ | 25 | 29.2% ± 9.1% |

**Table A.11.** Synthetic Training Data Volumes for Synthetic Augmentation.

| Class | 4-Class Synthetic Signals | 2-Class Synthetic Signals | Real Signals (Baseline) |
|---|---|---|---|
| ()Control | 15 000 | 30 000 | 2386 |
| 2.0 | 15 000 | 10 000 | 2667 |
| 2.5 | 15 000 | 10 000 | 1625 |
| 3.0 | 15 000 | 10 000 | 534 |
| Overall | 60 000 | 60 000 | 7212 |

**Table A.12.** Statistical analysis of the five severity-discriminative gait features.

| Kruskal–Wallis and Spearman Analysis | | | | |
|---|---|---|---|---|
| Feature | H | $p$(KW) | $\epsilon^2$ | $\rho$ [95% CI] |
| Stance % GC | 62.53 | <0.0001 | 0.21 | 0.29 [0.15, 0.41] |
| Double Support % GC | 90.97 | <0.0001 | 0.31 | 0.36 [0.23, 0.48] |
| M-shape Ratio | 41.70 | <0.0001 | 0.14 | −0.28 [−0.40, −0.14] |
| Stride Time CoV | 47.73 | <0.0001 | 0.16 | 0.29 [0.16, 0.41] |
| Swing Duration CoV | 49.59 | <0.0001 | 0.17 | 0.27 [0.14, 0.39] |
| Dunn’s Post-Hoc Tests (Holm Corrected) | | | | |
| Feature | C–2.0 | C–2.5 | C–3.0 | |
| Stance % GC | 0.0009 | <0.0001 | 0.0002 | |
| Double Support % GC | <0.0001 | <0.0001 | <0.0001 | |
| M-shape Ratio | 0.0141 | <0.0001 | <0.0001 | |
| Stride Time CoV | 0.0110 | <0.0001 | <0.0001 | |
| Swing Duration CoV | 0.0016 | <0.0001 | <0.0001 | |
| Dunn’s Post-Hoc Tests (Holm Corrected) | | | | |
| Feature | 2.0–2.5 | 2.0–3.0 | 2.5–3.0 | |
| Stance % GC | <0.0001 | 0.1364 | 0.3065 | |
| Double Support % GC | <0.0001 | 0.0339 | 0.3128 | |
| M-shape Ratio | 0.0417 | 0.0003 | 0.0204 | |
| Stride Time CoV | 0.0027 | 0.0027 | 0.2524 | |
| Swing Duration CoV | 0.0095 | 0.0061 | 0.2279 | |

**Table A.13.** Alternative Interpretations of Classification-Performance Improvements Obtained Through Synthetic Augmentation.

| Observation | Result | Supports WGAN-GP? | Alternative View |
|---|---|---|---|
| Real-only CNN | 31.8% | Above chance | Small dataset |
| TSTR | 77.1% | Useful synthetic signals | Generator-specific patterns |
| Real + Synthetic | 76.3% | Strong gain | More training data |
| TSTR vs Real + Synthetic | <1% | High fidelity | Little real-data contribution |
| H&Y 3.0 | 99.9% recall | Minority-class benefit | Class balancing |
| SMOTE / Classical | Limited gain | Supports WGAN-GP | Data volume dominates |